\documentclass[essd]{copernicus}

\begin{document}
\nolinenumbers

\title{\textsc{AttEv-DE}: A dataset on the attention to climate-related events abroad in German news from 2000 to 2024}

% \Author[affil]{given_name}{surname}

\Author[1,2][brielen.madureira@uni-leipzig.de]{Brielen}{Madureira} %% correspondence author
\Author[1,3]{Andreas}{Niekler}
\Author[2,4]{Mariana Madruga de}{Brito}

\affil[1]{LeipzigLab -- Climate Discourse, Leipzig University, Germany}
\affil[2]{Helmholtz Centre for Environmental Research, Germany}
\affil[3]{Computational Humanities, Leipzig University, Germany}
\affil[4]{Geography of the Society and the Environment, Leipzig University, Germany}

%% The [] brackets identify the author with the corresponding affiliation. 1, 2, 3, etc. should be inserted.

%% If an author is deceased, please add \deceased[$Deceased date if applicable$]{$Author number$} (e.g. \deceased[13 November 2015]{2}) at the end of the affiliations. The author number depends on the placement of the author in the author list, e.g. the third author has number 3.

%% If authors contributed equally, please add \equalcontrib{$Author numbers$} (e.g. \equalcontrib{1,3}) at the end of the affiliations. The author number depends on the placement of the author in the author list, e.g. the third author has number 3.

\runningtitle{AttEv-DE}

\runningauthor{Madureira, B.}

\received{}
\pubdiscuss{} %% only important for two-stage journals
\revised{}
\accepted{}
\published{}

%% These dates will be inserted by Copernicus Publications during the typesetting process.

\firstpage{1}

\maketitle

\begin{abstract}
	
This paper releases \textsc{AttEv-DE}, a novel dataset of attention to worldwide climate-related events in German news. It comprises time series of daily observations from 250+ news outlets for (wild)fires, floods and landslides in 209 countries from 2000 to 2024, grouped into more than 23k news events and various attention measures. With this contribution, we offer the community a ready-to-use resource that does not require the creation or replication of elaborate text processing pipelines. The paper describes the dataset construction procedure, which can be generalised to other news databases and hazards, and presents a multi-hazard descriptive analysis of the main properties of attention measures. \textsc{AttEv-DE} is a valuable resource to support studies on the relationship between media attention and international aid, political decision making and public discourse in Germany, a major player in the response to climate events worldwide. \textsc{AttEv-DE} can yield global, longitudinal studies on how attention patterns vary or evolve by hazard, period, region and groups of news outlets, as well as on the interaction between countries' features (e.g.~susceptibility to a hazard and socio-economic indicators) and coverage. 

\end{abstract}

%\copyrightstatement{} %% This section is optional and can be used for copyright transfers.

\introduction  %% \introduction[modified heading if necessary]

	Climate-related hazards, such as wildfires, floods and landslides, habitually catch news headlines: ``\textit{Vietnam mobilizes troops after heavy rains trigger flash floods and raise risks of landslides}'', ``\textit{Taiwan shuts schools and grounds flights as Typhoon Champi brushes by}'' or ``\textit{Brush fires spark in Southern California as hot weather and winds raise wildfire risk}''.\footnote{Examples from the Associated Press' Hub about the weather, available at \url{https://apnews.com/hub/weather}.} Such news texts are a rich source of diverse but unstructured information on when and where events occur, what triggered them, which communities were affected and which organisations were involved. News databases are thus being widely used for gathering information about (extreme) climate events, e.g.~to enrich disaster inventories or document their socio-economic impacts \citep{llasat-2009-floods,taylor-2015,alencar_flash_2024,avcioglu-2025-inventories,valkenborg-2026-hazminer}.
	
	However, news attention is not evenly distributed over hazards and places. Media coverage is modulated by various factors, making news ``a selective construction of reality'' \citep{stijn-2010}. Although the jury is still out on what constitutes the \textit{newsworthiness} of an issue, several factors have been proposed, including cultural proximity, relevance, frequency, unexpectedness, emotionalism, deviance, economic variables, timeliness, loss of lives, anticipated reader interest, newspaper agenda, and even chance, among many others \citep[inter alia]{galtung-ruge-1965,östgaard-1965,rosengren-1974,shoemaker-1987,chang-1992,freudenburg-1996,harcup-2017,geiss-2018}. This selectivity has consequences. \cite{eisensee2007} and \cite{Scott25012022}, for instance, argued that relief decisions can be driven by the (lack of) news coverage of disasters. Therefore, news databases also lay the foundation for analysing how attention cycles vary depending on hazard type and affected region, exposing inequalities in media coverage and its influence on humanitarian aid decisions.
	
	Germany is a particularly relevant case for such investigations. In 2025, it was the largest provider of Official Development Assistance among the Development Assistance Committee, with a contribution that surpassed USD 29 billion.\footnote{Source: Organisation for Economic Co-operation and Development, available at \url{https://www.oecd.org/en/data/insights/data-explainers/2026/04/a-historic-decline-in-foreign-aid-preliminary-2025-oda-data.html}.} It is also a leading contributor to international climate finance, with 10.8 billion euros allocated in 2025.\footnote{Source: Federal Ministry for Economic Cooperation and Development, available at \url{https://www.bmz.de/en/issues/climate-change-and-development/climate-financing}.} Germany thus represents a major player in the response to climate events worldwide, substantiating the need to examine long-term trends in its media attention to climate-related events around the world. Although large databases of German news exist, such as \citep{Kriesch2025} and other proprietary services, they are not readily available resources when it comes to measuring attention to specific topics, which requires an elaborate information extraction pipeline. To our knowledge (Section \ref{sec:related}), there are no open access datasets tailored specifically for attention patterns in German media that meets all desiderata: \textit{long range} observations about \textit{multiple} hazards \textit{worldwide}, based on a \textit{diverse} sample of news outlets.
	
	In this paper, we close this gap by releasing \textsc{AttEv-DE}, a dataset of attention to worldwide climate-related events in German news. \textsc{AttEv-DE} comprises time series of daily news from 250+ news outlets for three hazard types in 209 countries from 2000 to 2024, grouped into more than 23k news events. To construct it, we consolidate our  prototype pipeline for identifying and segmenting relevant news into spatio-temporal clusters \citep{madureira-etal-2026-retrieving,madureira-etal-2026-loud}. Besides refining the data processing method, this work presents a multi-hazard comparison regarding the structural characteristics of identified attention waves, including measures of media attention such as news volume, peak height and coverage duration. \textsc{AttEv-DE} let the attention dynamics be compared across hazards, countries and years at the global scale. It offers researchers an empirical basis for inquiring whose suffering is made visible in news coverage, for tracing how climate events abroad shape public discourse and how this is translated into political action in Germany.

\section{Related work}
\label{sec:related}

	\subsection*{Media coverage of events abroad}
	
		Since the seminal work by \citet{galtung-ruge-1965}, who analysed how crises in Congo, Cuba and Cyprus are portrayed in Norwegian newspapers, numerous works have examined how a country's media, such as television or newspapers, cover events in other countries \citep[inter alia]{adams-1986,chang-1992,wu-2007,aalberg-2013,ndlela-2017,buarque-2023}. Germany, in particular, has been subject to investigations about e.g.~the decline in foreign news reporting on TV \citep{altmeppen-2010}, the constructed image of Latin American  \citep{cazzamatta-2020} and Eastern European countries \citep{weber-2010}, the role of a news agency in selecting foreign news \citep{wilke-1994} and the influence of cultural proximity in the coverage of deaths \citep{hanusch-2008}.
	
	\subsection*{Dynamics of media attention}
	
		News alternate between periods of focusing more, less or not at all on certain topics, which \citet{geiss-2018} described as ``the ebb and flow of issues in the media''. Given the inherent temporal nature of news production and publication, observations can be represented as a time series, which lends itself into inquiries of its dynamics and evolution. Indeed, several works have scrutinised the drivers and behaviour of so-called media attention cycles \citep[inter alia]{brossard-2004,hollanders-2008,geiss-2011,downs2016up,chung-2018,lugos-2026}.
		
		\citet{boydstun-2014}, for instance, delineated the mechanisms of \textit{media storms}, which manifest themselves as ``a sudden surge in news coverage of an item, producing high attention for a sustained period'' and differ from the usual up-and-down movements with brief spikes of media attention. \citet{atteveldt-2018} further stressed the need to understand what kinds of events yield such news waves as well as under which circumstances they form and end. For that, they proposed automatic methods for identification and measurement using properties such as frequency, shape and content. More recently, \citet{markus-2026} presented a data-driven typology based on structural characteristics such as surges, declines and peaks.
		
		\citet{an-2017} conducted a large-scale study of media attention dynamics, investigating \textit{what} attracts media attention and \textit{how} the coverage changes over time. They examined attention spans (duration of coverage) of top topics by country, concluding that the median duration is only 1 day, and displayed four representative temporal shapes of media attention to recurring topics. \citet{paimre-2018} explored the notion of ``attentionscape'', i.e.~the landscape of available attention distributed over topics in the media at a given period. They claimed that media attention has a \textit{temporal intensity} dimension, which can be quantified as the number of articles published in a time period in one or many media channels. From those counts, various measures can be derived. \citet{geiss-2018}, focusing on \textit{spikes} (``short or mid-term phases of extraordinarily high media attention'') and also considering intensity of coverage, identified basic components of issue dynamics (intensity of spikes, baseline coverage, frequency of spikes and oscillation of spikes) to define typical profiles of news issues (routine, launching, bursting, struggling and flatline). 
	
		\begin{figure*}[t]
			\includegraphics[width=12cm,trim={0cm 8.5cm 0cm 0cm},clip]{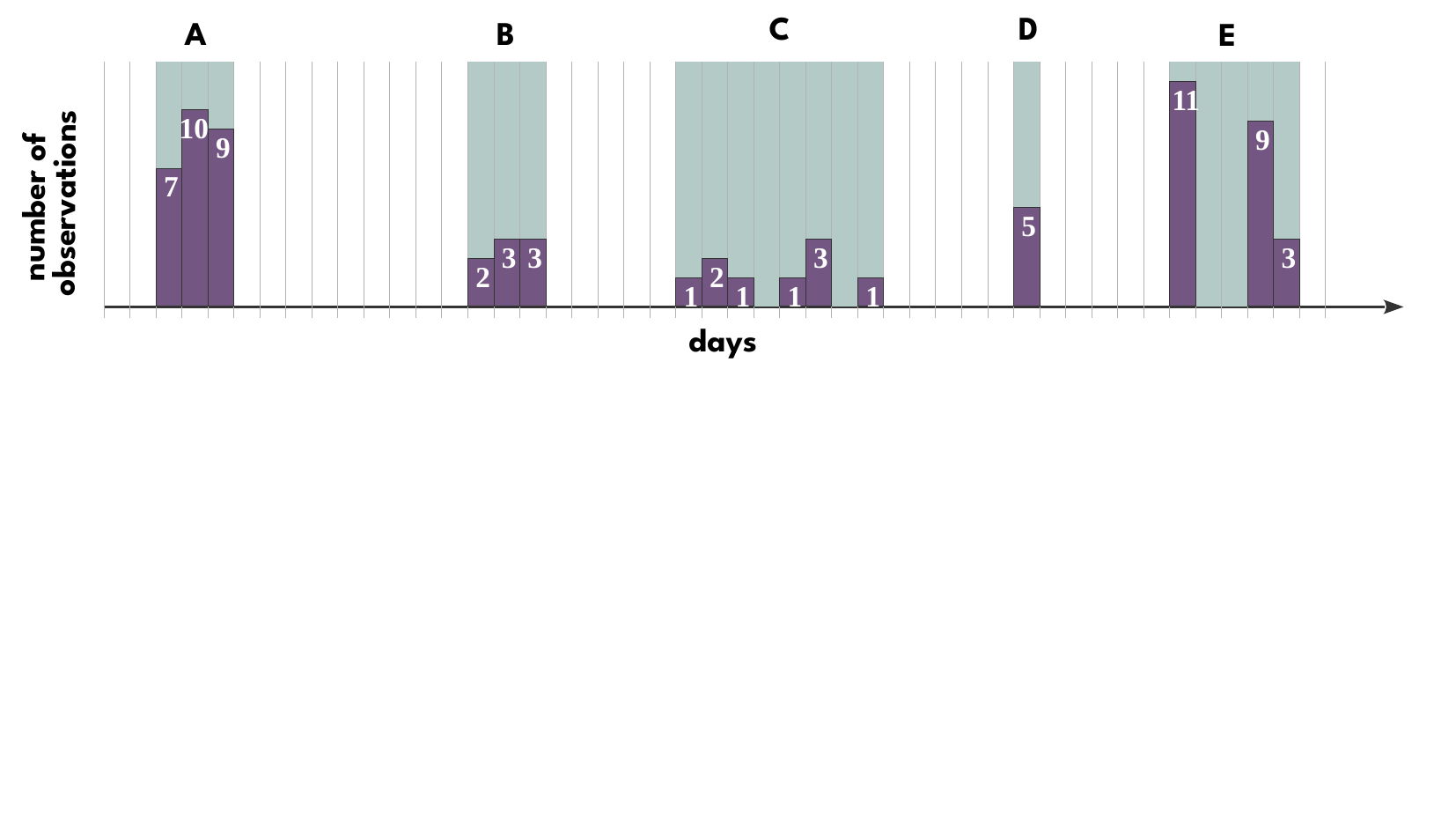}
			\caption{Constructed example of how daily attention counts were segmented into news events with varying shapes. Each shaded block A-E represents a news event.}
			\label{fig:example}
		\end{figure*}
		
	\subsection*{Datasets of news about hazards} 
	
		Databases of news about climate events can assist the progress of various fields: research on climate impact and adaptation requires reliable historical data on frequency and consequences of events \citep{debrito2026assessingsocioeconomicclimateimpacts}, linguistics examines discourse and language use pertaining to climate and natural hazards \citep{eriksen-2010,potts-2015,grundmann2022}, and social sciences seek to understand the dynamics and biases of media attention to disasters \citep{stijn-2014}. Among the latter, recent works delimited the investigation by considering news only in English \citep{yan-2018,kong2026}, relying on inherently incomplete external inventories to query news databases \citep{cai_2025} or including only a few news outlets in Germany within a global sample \citep{fetzer-2026}.

		German news databases have enabled various analyses, for instance about the impacts of droughts in Germany \citep{sodoge-drought-2023,alencar_flash_2024,Sodoge2024}, the media coverage of carbon capture and storage \citep{otto-2022}, the attention to climate change \citep{schaefer-2014}, a specific flood event in Germany \citep{brito-2025,rittlinger-2026} and the factors that influence the coverage of disasters \citep{beecken-2026}. They differ from \textsc{AttEv-DE} in having had a narrower scope (e.g.~investigating climate as a broad topic or assessing only a short period, only local events, only a single hazard type, or only a few news outlets) and often did not release an accompanying dataset with reusable attention measures.
		
		% fetzer-2026: For each country, we included at most five sources
		% sodoge-drought-2023: droughts in Germany between 2000 and 2021.
		% Sodoge2024: 2018–2022 multi-year drought in Germany
		% otto-2022: coverage of CCS in German newspapers over the last 20 years on the basis of a quantitative analysis of about 4000 newspaper articles
		% rittlinger-2026: West Germany flooding event 2021 as a case study
		% beecken-2026: two years of media coverage in two leading German (online) newspapers nd a popular TV news show
		% alencar_flash_2024: FDs in Germany between 2000 and 2022

\section{Formalisation of news events and attention measures}
\label{sec:formalisation}

	Before proceeding to the data, we set the working definitions that guided the construction of \textsc{AttEv-DE}, refining the conceptualisation in previous work \citep{madureira-etal-2026-retrieving,madureira-etal-2026-loud}. This formalisation can be instantiated with various news databases and hazard types. Here, we assume the availability of a large sample of news articles in German that report on or mention climate-related events in countries other than Germany (Section \ref{sec:prep} describes how our sample was constructed). News about Germany were not considered since the coverage of local events is assumed to follow different attention patterns.
	
	\textsc{AttEv-DE} arranges media attention measures along two main axes: hazard type (i.e.~fire, flood and landslide) and country. Let $D_h=\{a_1, \dots, a_n\}$ be the set of German news articles about hazard $h$ geolocated at the country level. A \textit{unit of media attention} $u_{h, c}=(d, o)$ to $h$ in country $c$ was represented by the fact that a news outlet $o$ on a date $d$ mentioned $h$ in $c$ in at least one news article.\footnote{Unlike \citep{madureira-etal-2026-loud}, who considered each entry $a_i \in D$ as a unit, our definition is less susceptible to the pervasive issue of repeated entries for the same news outlet identified in the news dataset (see Section \ref{sec:prep}).} Each $(h, c)$ pair was then mapped to a sequence of \textit{observations} of such units $O_{h,c} = (u_{h,c}^i)_{i=1}^{K}$. If a news article referred to a hazard in more than one country, a copy was added to each country's observations. Hazard types were also treated separately: if a news article mentioned more than one hazard, a copy could appear in each $D_h$. 
	
	The primary proxy for the media attention to a hazard in a country was the daily count of attention units $C(h, c, d') = |\{x \in O_{h,c} \mid date(x) = d'\}|$, i.e.~how many news outlets published news articles about a hazard type and country on day $d'$. These counts formed time series $T_{h,c}$ for each $(h, c)$ pair with the daily counts in the period, namely Jan 1, 2000 to Dec 31, 2024 in this dataset. 
	
	We further named as \textit{active days} in a time series those with $C(h, c, d') > 0$ and as \textit{inactive days} those with count $0$. The time series for each country were very sparse, with a vast majority of inactive days (see empirical evidence in Section \ref{sec:analysis}). Thus, the daily counts could be straightforwardly grouped into what we defined as \textit{news events}: subsets of observations occurring on contiguous days about the same hazard and country, relying on a parameter $\theta$ to set the minimum number of days between news events close in time. 
	
	Figure \ref{fig:example} shows a constructed example of a segmented time series. The active days are grouped into five news events (A to E) using $\theta=5$ (in other words, sequences of up to 4 inactive days can be part of an ongoing news event). Each news event is thus a sequence of integers representing the daily unit counts from the first to the last event day (both active days by definition). The term \textit{news event} is used to refer to ongoing activity \textit{in the news flow}; they do not always discuss novel issues in the real world (e.g.~because past facts resurface often and multiple occurrences can be aggregated in the same news article).
	
	Four main attention measures were computed for each news event to capture their structural characteristics: 
	
	\begin{itemize}
		\item \textbf{duration}: the number of days from the first active day to the last active day. The duration of News Events A-E is $3, 3, 8, 1$ and $5$, respectively.
		\item \textbf{volume}: the total number of units, equivalent to the sum of the daily counts during the news event. The volumes for News Events A-E are $26, 8, 9, 5$ and $23$, respectively.
		\item \textbf{peak height}: the maximum daily count during the news event; in face of multiple days with the same count, the peak was the one that came first. For instance, News Event A has a peak with height $10$ on the second day, whereas News Event B peaks on the second day with height $3$.
		\item \textbf{number of news outlets}: how many unique news outlets contributed with attention units during the news event.
	\end{itemize}
	
	Besides, auxiliary measures were used to capture the temporal profile of attention measures:
	
	\begin{itemize}
		\item \textbf{count sequence}: the full sequence of daily counts during a news event. For Event C, it is $(1,2,1,0,1,3,0,1)$. The counts can go up, down or stay constant from one day to another.
		\item \textbf{days to peak}: the number of days before the peak day. Event A takes $1$ day to peak, whereas Event C takes $5$ days.
		\item \textbf{days to fade}: the number of days after the peak day. Events A and B take one day to fade, whereas Event E takes $4$.
		\item \textbf{left volume weight}: the proportion of attention units before the peak day. For Event C, it is $5 / 9$.
		\item \textbf{peak volume weight}: the proportion of attention units at the peak day. For Event C, it is $3 / 9$.
		\item \textbf{right volume weight}: the proportion of attention units after the peak day. For Event C, it is $1 / 9$.
	\end{itemize}
		
	Finally, we distinguished between three typical manifestations of attention: \textit{blips} refer to news events that last one day and have a single observation; \textit{spikes} refer to news events that last one day (such as Event D), including the blips; and \textit{streams} refer to news events lasting more than one day (Events A, B, C and E).

\section{Data preparation: news selection, relevance classification and geolocation}
\label{sec:prep}

	\begin{figure*}[t]
		\includegraphics[width=10cm,trim={0cm 4cm 0cm 0cm},clip]{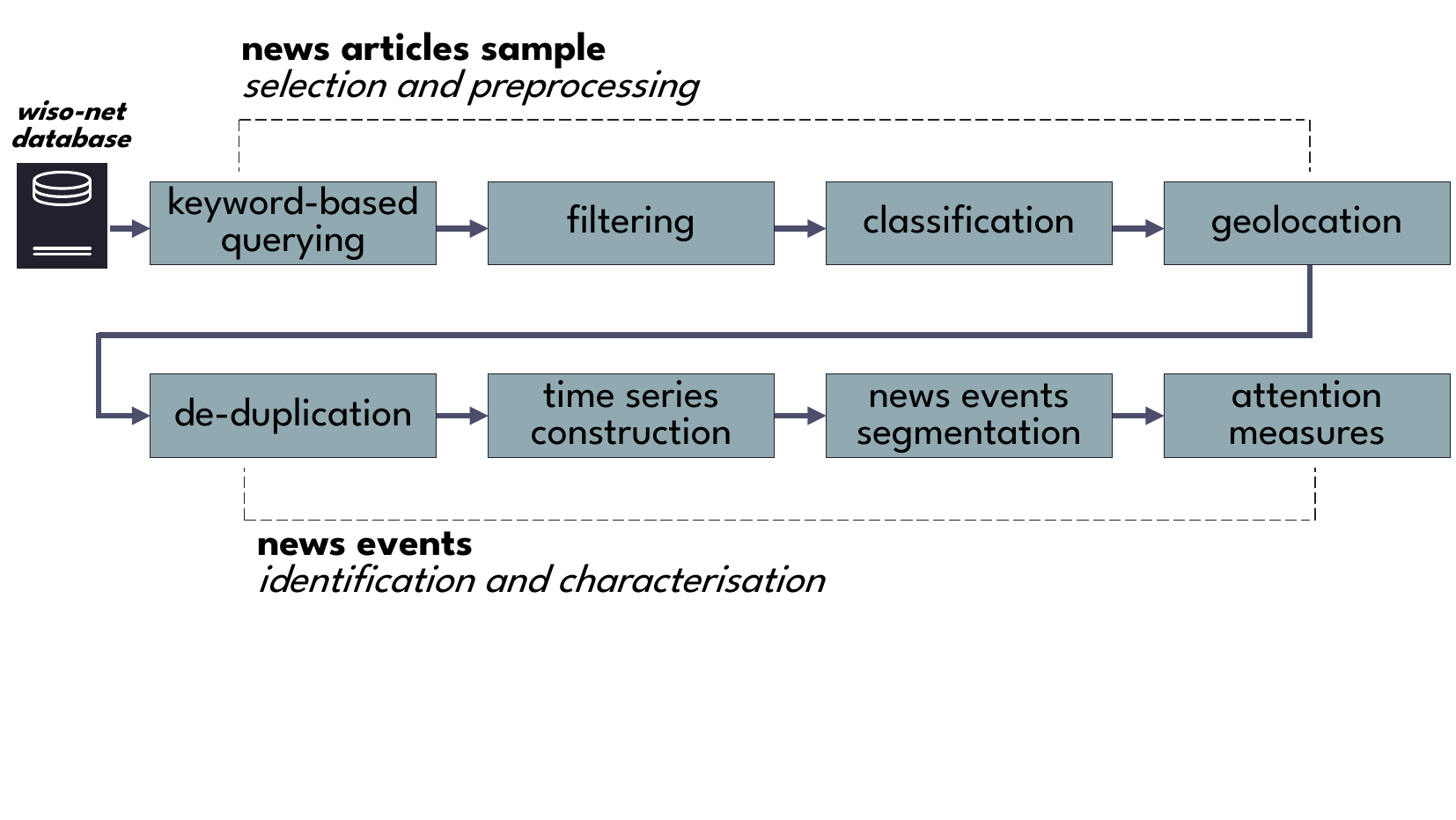}
		\caption{Data processing pipeline for the creation of \textsc{AttEv-DE}.}
		\label{fig:pipeline}
	\end{figure*}

	The news articles processing pipeline, illustrated in Fig.~\ref{fig:pipeline}, builds upon the prototype procedure and gold standard annotation introduced in previous workshop papers \citep{madureira-etal-2026-retrieving,madureira-etal-2026-loud}. The pipeline was improved with the inclusion of a de-duplication step to correct artefacts in the news database and extended to fire and flood, unifying the three hazards into a self-standing dataset. The main steps and modifications are summarised in this section, as well as the new results; further specific details are available in those publications. Table \ref{tab:wiso} shows the number of entries kept at each processing step for each hazard type.
	
	% retrieval and selection
	Candidate news articles were retrieved from the \texttt{wiso-net} news aggregation database (\url{https://www.wiso-net.de/}), which was queried with a pre-defined list of keywords hand-crafted by domain experts for each hazard type separately (see Appendix \ref{app:details}), similar to the approach in \citep{li-etal-2024-using-llms}. The period ranged from Jan 1, 2000 to Dec 31, 2024. A series of rule-based filters was applied in order to reduce the number of unrelated news articles and the amount of local news about hazards in Germany. For instance, news articles with fewer than 30 tokens, more than 1,700 tokens, no mention of a foreign location or a large proportion of non-alphabetical characters were excluded. The complete description is in Appendix \ref{app:details}.
	
	% annotation
	% classification + eval, geolocation + eval
	News articles were then classified via a two-step procedure: relevance (i.e.~identification of news articles that refer to a concrete hazard event) followed by geolocation extraction at the country level. Both tasks were performed using the open-weight model \texttt{google/gemma-4-31b} (\url{https://huggingface.co/google/gemma-4-31B}) in our local infrastructure with the prompts in Appendix \ref{app:files}.
	
	Upon closer inspection of the database, we noticed a non-negligible number of repeated entries that differed only slightly (e.g.~in their identifiers or in minor text edits). As an additional step to refine the pipeline, we excluded all entries but one that had the \textit{same text type} published by \textit{the same news outlet}, to avoid artificially inflating attention measures due to a data artefact. Instead of relying only on exact duplicates, we estimated the Jaccard similarity between texts using the MinHash procedure \citep{broder-1997}, to make computations feasible for the large database. Texts with a similarity score of at least 0.8 were considered to be duplicates, following previous work on similar data that used 0.75 or 0.95 \citep{sodoge-drought-2023,brito-2025}. This was still a conservative threshold that may not have captured all near duplicates, but reducing it further could also lead to inappropriately grouping different text types with a large portion of shared vocabulary.  Near-identical texts attributed to different news outlets in the database still counted as separate attention units, since each copy potentially attracted different readers.
	
	% sodoge-drought-2023: Jaccard 0.95
	% brito-2025: 0.75
	
	Because a unit of attention was defined per outlet and date, if an outlet published several articles about the same hazard and country on one day, they were collapsed into a single attention unit. The last row in Table \ref{tab:wiso} represents the final sample of relevant geolocated news, which was organised into observations $O_{h,c}$ for each hazard and country, yielding time series $T_{h,c}$. 
	
	Each time series was then segmented into news events and used to compute media attention measures, following the formalisation in Section \ref{sec:formalisation}. On average, each $T_{h,c}$ comprised only 1.27\% of active days (std=$2.98$). Apart from a few outliers with up to 26\% active days, all time series had less than 15\% of active days, with a distribution whose third quartile was 0.87\%. Based on such sparseness, the segmentation parameter was set to $\theta=5$, in order to balance between not grouping the coverage of different news issues (higher $\theta$) and not splitting the attention to the same news issue (lower $\theta$).
	
	%The outliers were the time series for floods in the USA, India and Italy, with 25.4\%, 18.4\% and 15.6\% of active days, respectively, and 23.6\% for fires in the USA. 
	
	\begin{table*}[t]
			\caption{Number of news articles kept after each processing step.}
		
		\begin{tabular}{lrrr l}
			\tophline
			& \textbf{Fire} & \textbf{Flood} & \textbf{Landslide} & \textbf{Description}\\
			\middlehline	
			
			\textbf{Retrieved} & 531,857 & 2,806,101 & 317,036 & All entries in the news database that matched keywords \\
			\textbf{De-concatenated} & 549,438 & 2,855,175 & 330,158 & Separation of part of the concatenated texts into individual entries \\
			\textbf{Filtered} & 158,743 & 586,810 & 88,940 & Rule-based filtering of unrelated texts \\
			\textbf{Relevant} & 87,377 & 328,464 & 61,483 & Classified as relevant by the LLM\\
			%\textbf{Post-processed} & - & 317,973 & - & Removal of an inaccurate keyword \\
			\textbf{Unique texts by news outlet} & 78,567 & 281,603 & 55,441 & Exclusion of repeated texts for the same news outlet\\
			\textbf{Geolocated abroad}  & 67,697 & 163,354 & 49,857 & Geolocated outside of Germany with a valid ISO \\
			\textbf{Unique by day} & 62,782 & 144,533 & 48,385 & Removal of daily country duplicates for the same outlet \\
			
			\bottomhline
		\end{tabular}
		\belowtable{See Appendix \ref{app:details} for details. The fifth step also includes the removal of an inaccurate keyword for flood.} 
		\label{tab:wiso}
		\end{table*}
		
	\subsection*{Evaluation in the gold standard}
	
	The model's performance in relevance classification and geolocation extraction was evaluated against the human-annotated gold standard from \citep{madureira-etal-2026-retrieving}, which contained 450 randomly selected documents for each hazard labelled with information on relevance and country. We applied a more strict Jaccard similarity threshold of 0.4 to remove near-duplicate texts that remained in the gold standard, in order to avoid distorting the performance assessment.
		
	Table \ref{tab:gold-eval} shows the evaluation results. For classification, the F1-score was at least 0.84, with recall higher than precision. In geolocation, at least 83\% of the articles exactly matched the annotation, whereas at least 92\% overlapped in at least one country. These performance estimates were satisfactory for this context, given the challenges in processing the variability in news texts at scale.\footnote{The geolocation performance was measured in texts that were classified as relevant by both the humans and the model, to avoid penalising the geolocation model with mistakes of the relevance classifier. Because of this and the more strict removal of near-duplicates, the values for landslide differ slightly from those reported by \citet{madureira-etal-2026-loud}.}
	
	\begin{table*}[t]
		\caption{Evaluation of the relevance classifier and the geolocation extraction with respect to the gold standard.}
		
		\begin{tabular}{l | rrrrr | rrr}
			\tophline
			& \multicolumn{5}{c|}{\textbf{Relevance}} & \multicolumn{3}{c}{\textbf{Geolocation}} \\
			& $N$ & \% Relevant & Precision & Recall & F1 & $N$ & Overlap & Exact \\
			\middlehline
			\textbf{Fire} & 450 & 41.55 & 0.83 & 0.97 & 0.90 & 183 & 0.97 & 0.89 \\
			\textbf{Flood} & 449 & 43.20 & 0.76 & 0.93 & 0.84 & 182 & 0.92 & 0.83 \\
			\textbf{Landslide} & 445 & 58.20 & 0.86 & 0.97 & 0.91 & 252 & 0.94 & 0.89 \\
			\bottomhline
		\end{tabular}
		
		%\belowtable{.} 
		\label{tab:gold-eval}
	\end{table*}

\section{Data structure}

	The dataset has three parts: \textit{observations}, \textit{time series} and \textit{events}. The file \texttt{observations.parquet} contains all included observations, consisting of a hazard, country, date, news outlet and news article identifier. This is the raw data used to construct the time series and news events. We release it so that users have the freedom to group the observations in other ways if needed. The file \texttt{timeseries.parquet} contains the daily counts of media attention units for each hazard and country in the whole period from Jan 1, 2000 to Dec 31, 2024. Finally, the main file \texttt{news\_events.parquet} contains all identified news events (using $\theta=5$) with the respective attention measures. The documentation of each data field is in Appendix \ref{app:files}. An additional file named \texttt{daily\_outlet\_counts.csv} is a table indicating which news outlets appeared in the news database in each day, in order to enable normalisation and detailed analyses by news outlet.
	
\section{Data analysis}
\label{sec:analysis}

	\textsc{AttEv-DE} consists of 23,216 news events, derived from 321,342 attention units distributed over 209 countries and 266 news outlets (among the 385 included in the database in varying periods). In this section, we present the main characteristics of the measure values, the temporal and spatial distributions of news events and the shapes of attention waves. Our main purpose here is to demonstrate the basic properties of the released dataset. Future investigations should dive deeper into the multitude of interactions between the various attention measures and dimensions (news outlets, time, hazards and locations).

	A few cardinal aspects of \textsc{AttEv-DE} should be made explicit for understanding its properties. What \textsc{AttEv-DE} aims to capture is essentially the periods in which hazard occurrence in a country was the subject matter of German news. The dataset makes no distinction between news articles whose main purpose is to report on an climate event and those that just mention this theme \textit{en passant} within a distinct focal topic, neither between ongoing, recent or past real-world issues, nor between the cases when a mix of different real-world issues were covered concomitantly. Users should thus be aware that news events represent detected activities \textit{in the news flow}; they do not always stand as a signal for single new issues in the real world; in particular, because past events often recur in attracting media attention.

	% basic spread of each measure
	\subsection{Descriptive statistics of attention measures}
	
\begin{figure}[h]
			\includegraphics[width=7cm]{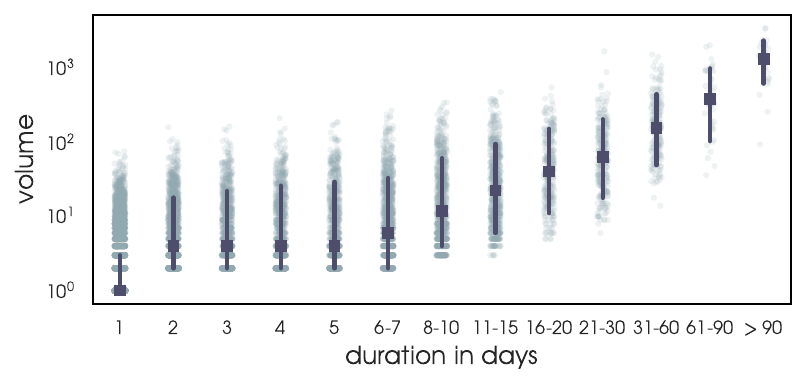}
			\caption{Relationship between volume and duration represented as the volume distribution per number of days. The bars represent the intervals containing 75\% of the observations and the markers stand for the median.}
			\label{fig:vol-dur}
		\end{figure}

		The majority of news events ($n=$14,587 or 62.8\%) were one-day spikes with up to 76 units, among which most were one-unit blips ($n=$10,888). The remaining 8,629 events had distributions whose third quartiles were 23 units for volume, 8 days for duration, 21 news outlets and 14 units for peak height. Their distribution also included 239 outliers representing periods of intense media attention, i.e.~more than 100 units in over 50 news outlets during more than 10 days and reaching peaks higher than 50. Figure \ref{fig:vol-dur} presents the relationship between volume and duration. Although volume increases for longer news events as expected, there is still considerable variation within each group, with part of the longer events having fewer attention units than those of shorter duration and vice versa.	
		
		\begin{table*}[t]
			\caption{Counts for each hazard in \textsc{AttEv-DE}.}
			
			\begin{tabular}{lrrrrrrr}
				\tophline
				& \textbf{Units} & \textbf{News events} & \textbf{Countries} & \textbf{Active days} & \textbf{News outlets} & \textbf{Blips (\%)} & \textbf{Spikes (\%)}\\
				\middlehline
				
				\textbf{Fire} & 82,632 & 4,017 & 131 & 5,121 & 259 & 47.2 & 61.6 \\
				\textbf{Flood} & 185,672 & 14,662 & 204 & 8,259 & 263 & 47.6 & 62.4 \\
				\textbf{Landslide} & 53,038 & 4,537 & 152 & 4,979 & 239 & 44.2 & 65.1 \\
				\bottomhline
			\end{tabular}
			
			\belowtable{Note: News events are hazard- and country-based in \textsc{AttEv-DE}. When news articles discussing more than one hazard and/or country formed a group, multiple news events (possibly with differing peak days) were listed separately for each $(h,c)$. Therefore, more than one peak may occur simultaneously and the sum of volume over all news events becomes larger than the number of units in the database.}  \label{tab:counts}
		\end{table*}
		
		\begin{figure}[t]
			\includegraphics[width=8cm]{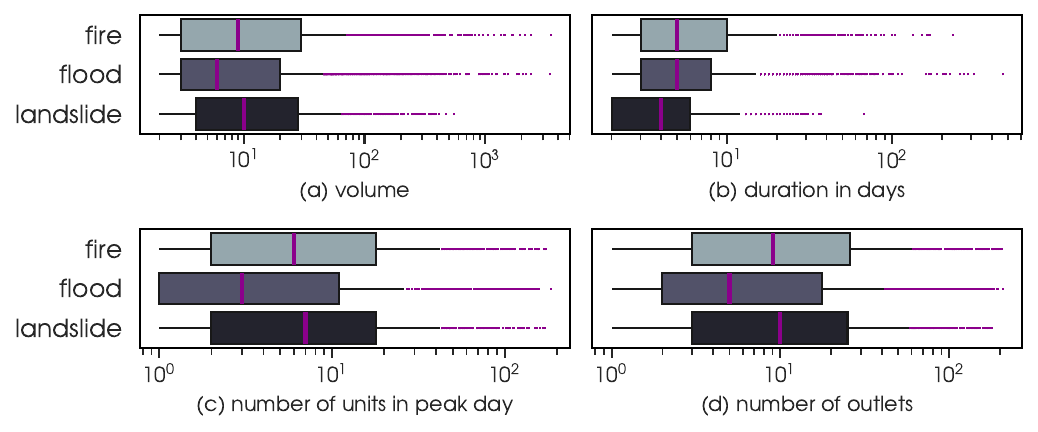}
			\caption{Distribution of the attention measures for news events with duration $>$ 1 day.}
			\label{fig:measures-dist}
		\end{figure}
		
		Since each hazard event varies in terms of frequency, onset abruptness, duration, impact, underlying causes, etc., their media coverage may also exhibit different properties. Table \ref{tab:counts} presents the basic counts for each hazard type. The flood subset had the most units, grouped into more than 14k news events (more than fire and landslide together). News articles about floods were published almost daily: more than 90\% of the 9,132 days in the period had at least one attention unit. Landslide had fewer units than fire, but formed more news events and covered more countries. News about landslides, as well as about fires, occurred on more than half of the days. The proportion of blips and spikes was comparable for the three hazard types.
		
		This reveals that, in general, the topic of climate events abroad appeared in the news on a nearly daily basis over the period, receiving almost uninterrupted attention. Fewer than 6\% of the days had no observations. Still, attention decomposed by hazard and country typically appeared as one-day spikes of one or just a few units. In other words, hazards in a country were covered sparsely across outlets, generally with low intensity and without immediate follow-up. That being said, a considerable number of news events (1,541 for fire, 5,506 for flood and 1,582 for landslide) were streams that attracted more attention for longer periods. 
		
		Figure \ref{fig:measures-dist} shows the distribution of the main attention measures, considering only the news events that lasted more than one day. In terms of total volume, the median for landslide was the largest (10), followed by fire (9) and flood (6). The third quartile for floods (20) was below those for the other two hazards, which reached 28 and 30. For duration, fire and flood had the same median number of days (5), only 1 day above landslide. Here, landslide had the lowest third quartile (6), followed by flood (8) and fire (10). The number of units on the peak day also had a larger median for landslide (7) than for fire (6) and flood (3). A similar pattern occurred for the median number of outlets, with 10 for landslide, 9 for fire and 5 for flood. Despite such differences, their distributions overlapped to a great extent, all exhibiting a long right tail, which may be explained by other factors such as country, time period and severity.
	
	\subsection{Temporal and spatial distribution of news events}
	
\begin{figure*}[ht]
			\includegraphics[width=17cm]{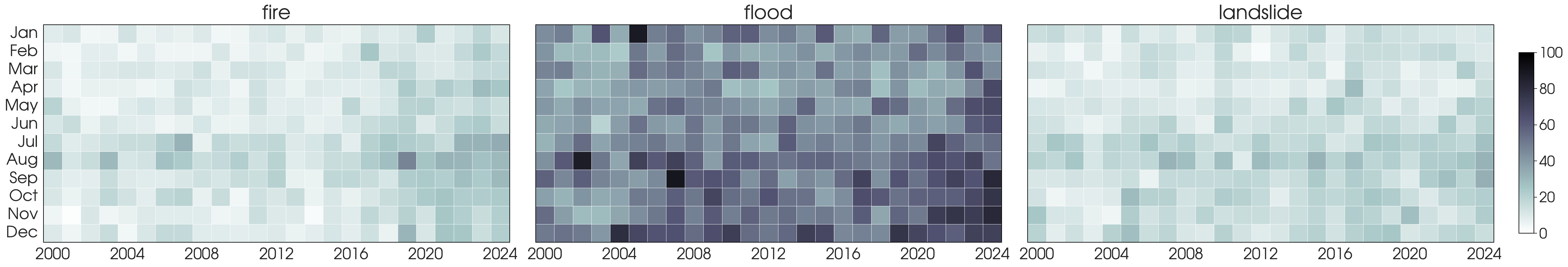}
			\caption{Monthly number of news events peaks in each year.}
			\label{fig:peaks-overview}
		\end{figure*}

		Figure \ref{fig:peaks-overview} shows an overview of the monthly number of attention peaks (the day with the most attention units during a news event) by hazard type. Peaks occurred in every month in the period. Flood had, on average, 48.8 (std=12.5) monthly attention peaks, with a minimum of 20 and maximum of 90. Fire had between 1 and 47 monthly peaks, with an average of 13.3 (std=7.1), similar to landslide with between 2 and 33 monthly peaks with mean 15.1 (std=6.0).
		
\begin{figure*}[h]
			\centering
			\fbox{\includegraphics[width=17cm]{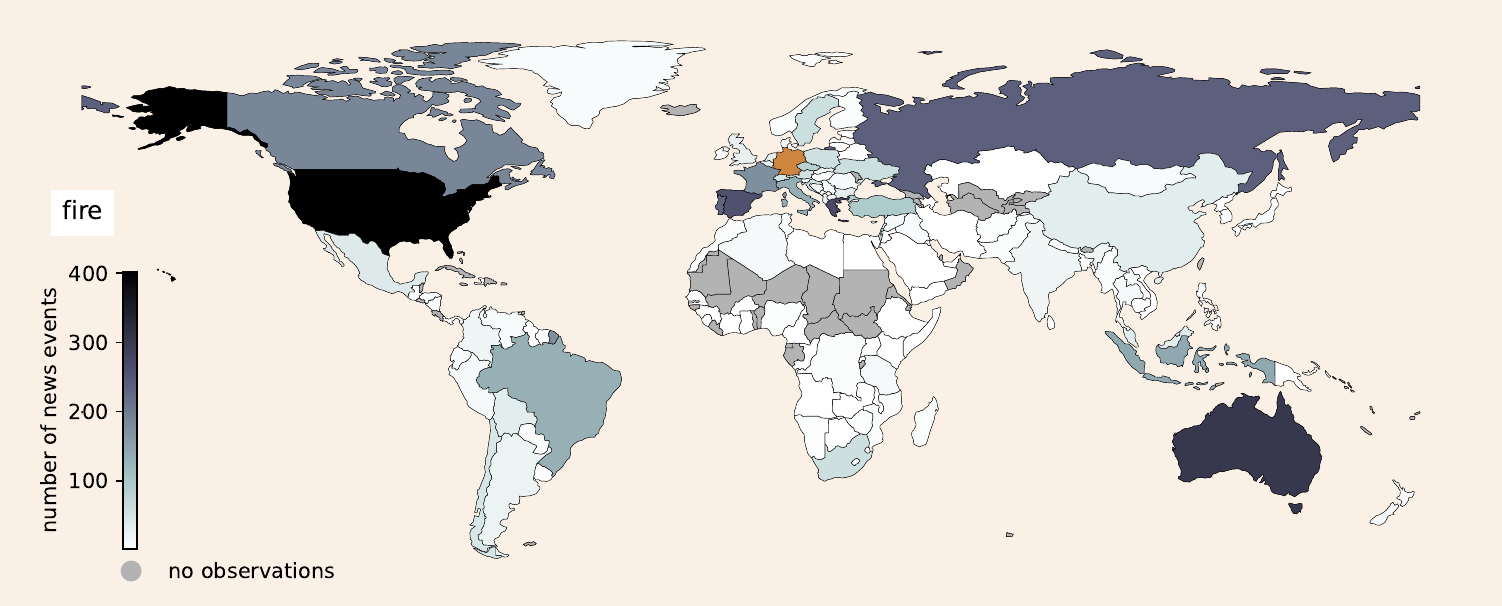}} 
			\vspace{0.3cm}
			
			\fbox{\includegraphics[width=17cm]{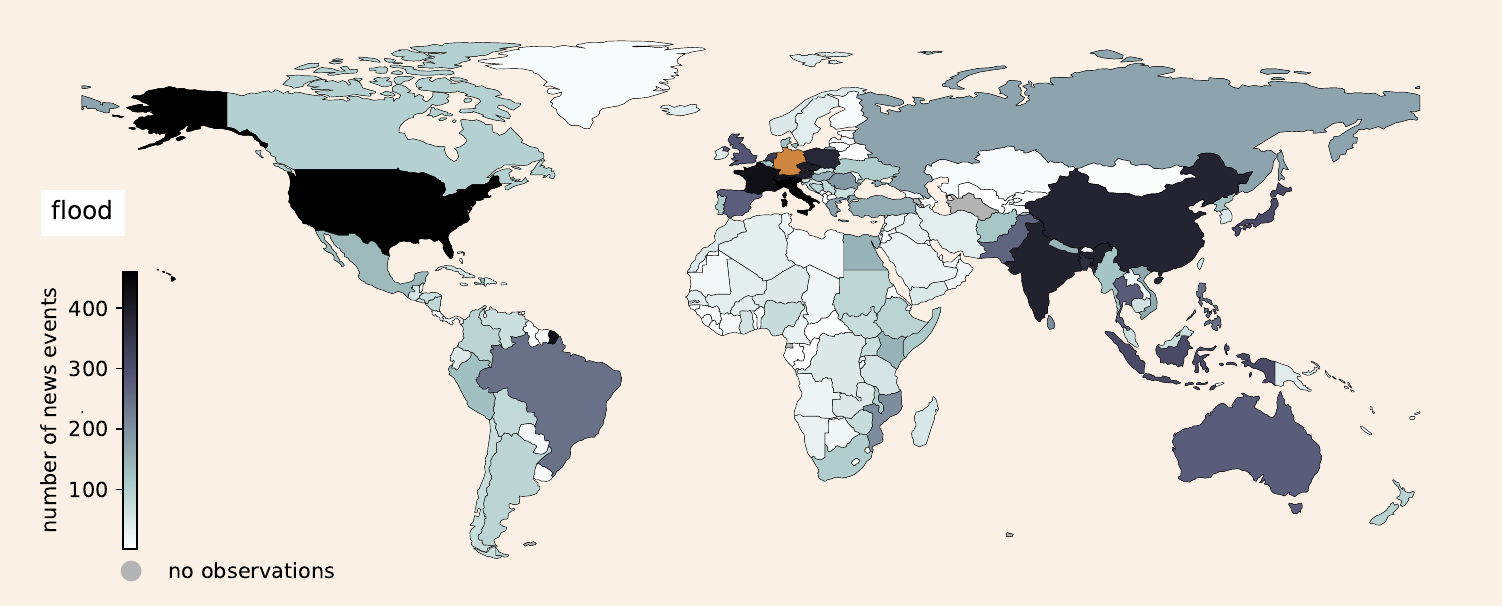}}
			
			\vspace{0.3cm}
			\fbox{\includegraphics[width=17cm]{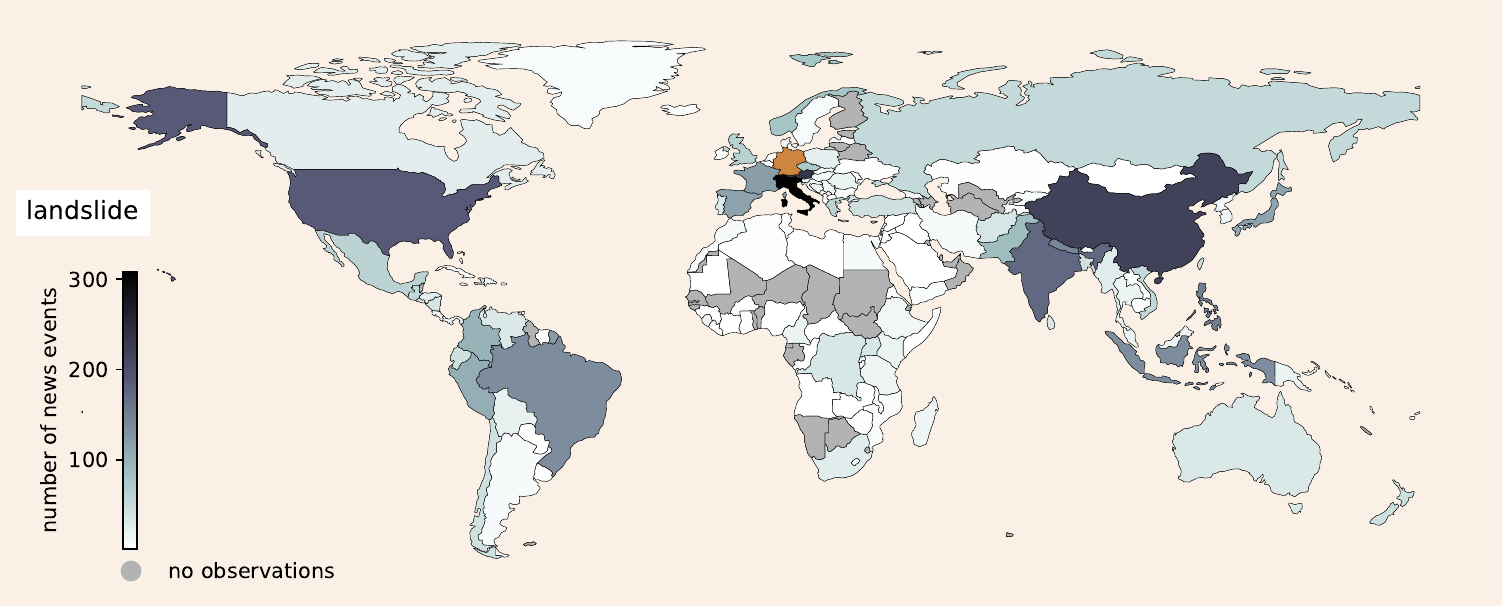}}
			\caption{World map with the number of news events about each hazard type. Local events in Germany (orange) were not assessed.}
			\label{fig:map-events}
		\end{figure*}

\begin{figure}[t]
			\includegraphics[width=8cm]{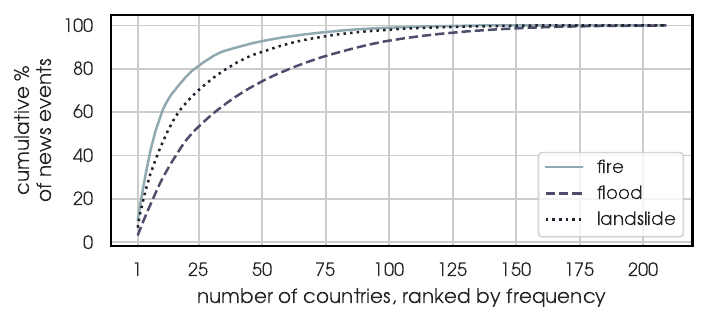}
			\caption{Cumulative percentage of the number of news events by country.}
			\label{fig:cumdist}
		\end{figure}

		The world maps in Fig.~\ref{fig:map-events} display the number of news events by country, illustrating that their spatial distributions were heavily concentrated in a few countries. Figure \ref{fig:cumdist} shows the cumulative percentages over ranked countries: the top 10 most frequent countries in each hazard already accounted for 58.20\% of the news events for fire, 44.01\% for landslide and 27.79\% for flood, and the top 25 countries added up to 81.40\% for fire, 70.24\% for landslide and 53.41\% for flood. The curve for flood increases at a slower rate, suggesting a more balanced distribution in relation to fire and landslide. 
		
		The 15 countries with the largest number of news events are presented in detail in Table \ref{tab:countries} for each hazard type with their active days and units (Table \ref{tab:all-countries} in the Appendix contains the complete list of countries). There is partial overlap among hazards: while USA, France, Indonesia and Italy figure among the top for the three hazards, Greece, for instance, is often subject to news about fires but not as much about floods and landslides. Besides, some countries had fewer news events but more attention units or active days than others.
		
		These results are evidence that, although news events about climate-related hazards were identified for 209 countries, a large portion of media attention was targeted at a subset of only 25 countries. Disproportions in coverage can be caused both by a country's likelihood and susceptibility to a hazard and by media reporting preferences \citep{madureira-etal-2026-loud}, a type of investigation now enabled by \textsc{AttEv-DE}.
	
		\begin{table*}[t]
			\caption{The top 15 countries with most news events by hazard in \textsc{AttEv-DE}.}
			
			\renewcommand{\arraystretch}{0.9}
			
			\begin{tabular}{lrrr|lrrr|lrrr}
				\tophline
				\multicolumn{4}{c}{\textbf{Fire}} & \multicolumn{4}{c}{\textbf{Flood}} & \multicolumn{4}{c}{\textbf{Landslide}} \\
				Country & Events & Days & Units & Country & Events & Days & Units & Country & Events & Days & Units \\
				\middlehline
				USA & 402 & 2,158 & 18,077 & USA & 460 & 2,320 & 16,406 & Italy & 308 & 618 & 4,544 \\
				Australia & 302 & 1,102 & 7,565 & Italy & 458 & 1,426 & 9,403 & Switzerland & 304 & 617 & 3,167 \\
				Greece & 268 & 1,119 & 10,731 & France & 426 & 1,131 & 5,728 & Austria & 237 & 512 & 3,164 \\
				Spain & 259 & 856 & 7,716 & Switzerland & 420 & 985 & 3,183 & China & 219 & 562 & 3,741 \\
				Russia & 237 & 712 & 3,621 & Austria & 396 & 1,149 & 6,258 & USA & 189 & 342 & 1,977 \\
				Portugal & 230 & 684 & 5,186 & Czechia & 394 & 1,255 & 5,019 & India & 173 & 378 & 2,630 \\
				Canada & 187 & 555 & 3,651 & India & 390 & 1,688 & 9,334 & Philippines & 152 & 407 & 3,563 \\
				France & 175 & 484 & 3,865 & China & 388 & 1,140 & 5,443 & Nepal & 143 & 310 & 1,529 \\
				Indonesia & 143 & 253 & 620 & Poland & 379 & 1,277 & 4,941 & Brazil & 136 & 353 & 2,724 \\
				Italy & 135 & 444 & 4,785 & Bangladesh & 364 & 836 & 2,734 & Indonesia & 136 & 290 & 2,662 \\
				Brazil & 132 & 396 & 2,379 & Netherlands & 336 & 646 & 1,810 & France & 120 & 174 & 884 \\
				Türkiye & 94 & 221 & 2,650 & Japan & 307 & 923 & 5,821 & Spain & 116 & 165 & 863 \\
				Czechia & 84 & 206 & 850 & Indonesia & 306 & 1,028 & 6,396 & Japan & 114 & 274 & 2,783 \\
				Israel & 76 & 131 & 502 & UK / N.~Ireland & 288 & 771 & 4,028 & Peru & 103 & 165 & 635 \\
				Sweden & 60 & 129 & 1,106 & Thailand & 276 & 1,150 & 7,404 & Colombia & 99 & 149 & 1,012 \\
				\bottomhline
			\end{tabular}
			
			\belowtable{Table \ref{tab:all-countries} in the Appendix shows all countries.} 
			\label{tab:countries}
		\end{table*}

	\subsection{Attention dynamics}
	
		Several works on collective attention characterise the dynamics of attention in some contexts by relying on the notion of a surge of interest in a topic that leads to a peak followed by a decay phase  \citep{wu-huberman-2007,Lehmann2012,Candia2018,DeDomenico2020,lugos-2026}. What we observed in this dataset specifically is that sequential attention actually manifested itself in varied patterns, sometimes only rising, or going down and up, and commonly ending abruptly instead of decaying smoothly.
	
\begin{figure*}[h]
			\includegraphics[width=15cm]{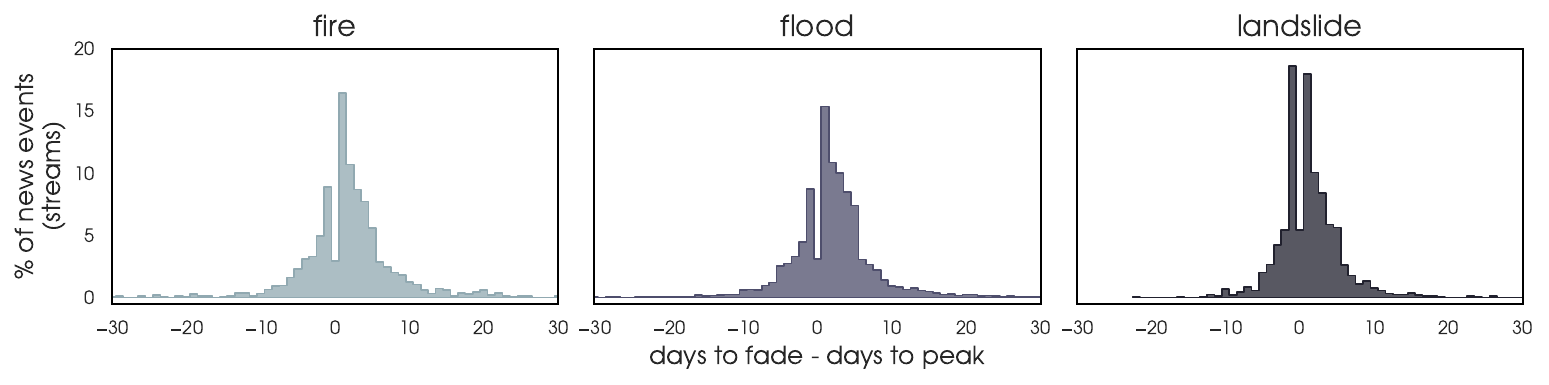}
			\caption{Distribution of duration and volume before and after the peak for news events that last more than one day. Rare values beyond 30 on each side are not shown to improve visibility at the centre.}
			\label{fig:days-dur}
		\end{figure*}

		To analyse how the attention measures usually evolved during news events, we set aside the one-day spikes, which are peaks without onset and offset. In 48\% of the streams, the peak occurs already in the first news event day. The cumulative portion is 84.8\% at the fifth day and 95\% of the stream peak up to the tenth day. Then, we also inspected how the duration and volume are distributed around the peak day. Figure \ref{fig:days-dur} shows the difference between the number of days after the peak and before the peak. Positive values mean that more days occurred after the peak than before. This part accounts for 67.2\%, 69.3\% and 58.2\% of the news events for fire, flood and landslide, respectively, showing a tendency for attention to fade slower and to peak. Landslide had 5.4\% with the same number of days to peak and to fade, slightly above fire (2.9\%) and flood (3.1\%). The remaining portion (the negative values) correspond to news events that took longer to peak than to fade. 
		
\begin{figure*}[h]
			\includegraphics[width=15cm]{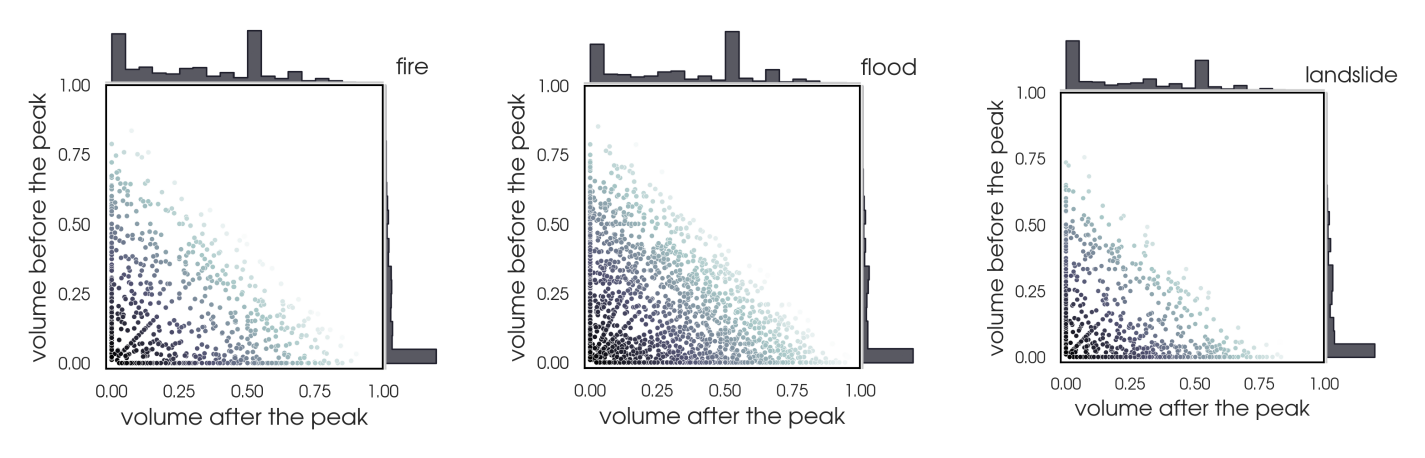}
			\caption{Scatter plot of volume weight before and after the peak day. Darker observations close to the origin represent news events with a larger concentration of volume at the peak day. Lighter observations are those with a peak volume weight near 0. The margin histograms represent the distribution of each measure.}
			\label{fig:before-after}
		\end{figure*}

		Figure \ref{fig:before-after} shows the distribution of volume weight before and after the peak day. The peak days tended to concentrate around half of the volume, whereas the days after the peak more often concentrated a higher volume than the days before. Despite the regions of higher density, where either the left or the right volume is near zero, the observations are spread over the whole range, indicating that the attention shapes are diverse.
		
\begin{figure*}[h]
			\includegraphics[width=14cm]{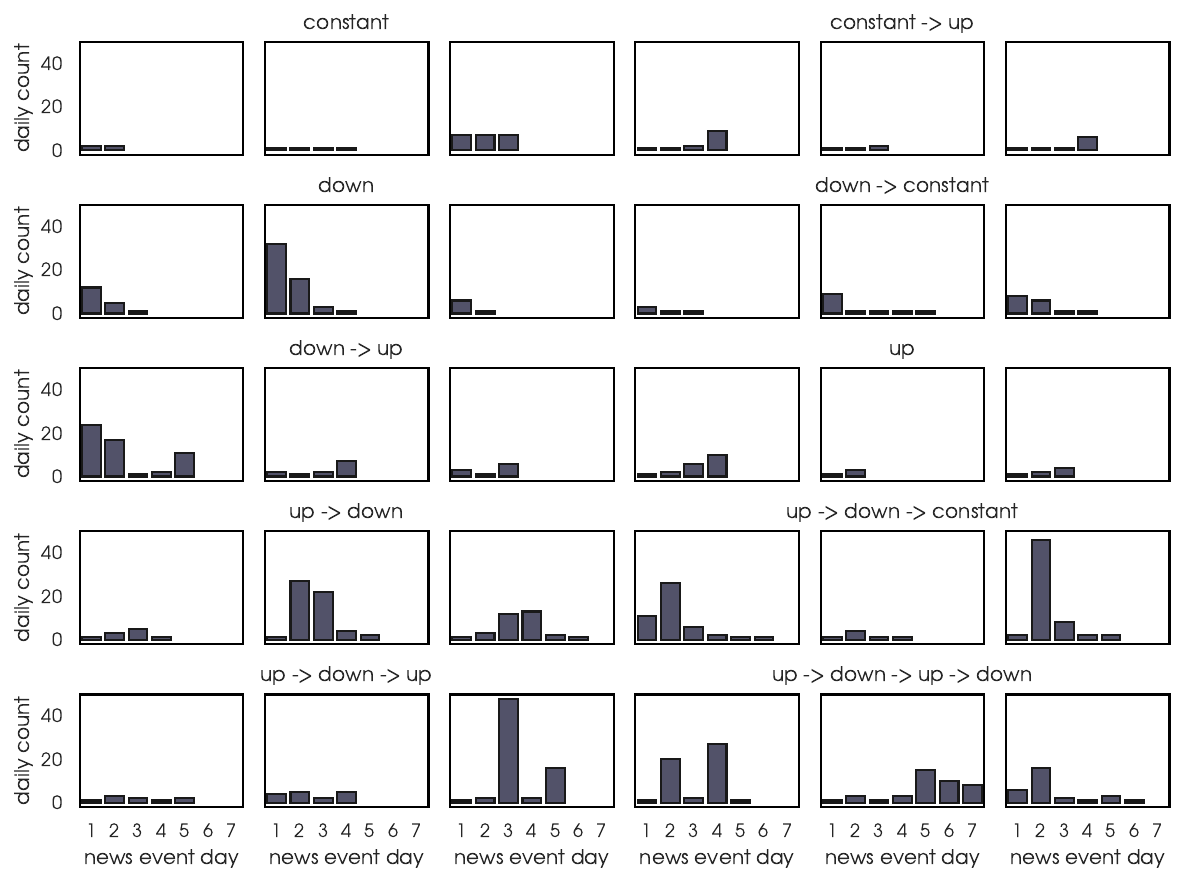}
			\caption{Examples of news events for the ten most common sequential attention patterns.}
			\label{fig:shapes}
		\end{figure*}

		We also profiled each news event by tracking whether the daily counts increased, stayed constant or decreased from one day to another, deriving sequences of unique movements in the same direction. Figure \ref{fig:shapes} illustrates three random examples for each of the 10 most common patterns. Here, only the news events that last more than one day and that comprised only active days were included (as these are the portions in the time series that are invariant to the choice of the hyperparameter $\theta$).

\section{Validation}
	
	The typical validation approach of direct alignment to external signals is not suitable for this dataset for three main reasons. First, widely used disaster inventories such as EM-DAT \citep{Delforge2025} and the platform ReliefWeb\footnote{\url{https://reliefweb.int/}, curated by the United Nations Office for the Coordination of Humanitarian Affairs} do not include hazard events with less drastic impacts, which may still be appear in the news. Second, news coverage is inherently distorted by implicit choices and the onset of media coverage can vary for each country. Finally, as argued in Section \ref{sec:analysis}, news events often refer to past or aggregated hazard events, rendering a mere temporal alignment to real-world observations inappropriate. These properties prevent, by definition, expecting a near one-to-one mapping to existing inventories. Instead, we manually inspected a sample of news events to judge the precision of the grouped news articles and the recall with respect to a few real-world events.

	\subsection{Quality of the identified news events}
	
		We created a random sample of 75 news events consisting of 30 spikes, 30 streams (with duration between 2-6 days and volume between 4-11 news articles) and 15 outliers (with volume $>$ 100, duration $>$ 10, peak height $>$ 50 and $>$50 outlets). We checked whether the identified news events were valid in two aspects: (i) whether the news articles are relevant, i.e.~mention a hazard event of the assigned category; (ii) whether the country was correctly extracted.
		
		For spikes, the sample contained 19 news events for flood, 9 for fire and 2 for landslide, covering 27 countries. There were 23 news events that clearly referred to specific and concrete real-world occurrences of the corresponding hazard. The other 7 were partially correct in at least being related to the hazard theme: tsunami waves in news events about flood, the hazard as a phenomenon in a location without referring to a specific occurrence, and risk or preparedness measures. The geolocation was correct for all but 4 news events; in 3 of them, the text referenced events in the extracted country but not the exact hazard in question. Most of these spikes consisted of a unique text type; the 4 spikes comprising more than one text type were still congruent in the covered topic. Among the correctly geolocated cases, 9 were discussing ongoing or very recent events (e.g.~the 2022 forest fires in the Gülnar District in Türkiye\footnote{ \url{https://reliefweb.int/report/turkiye/turkey-forest-fire-effis-afad-echo-daily-flash-09-september-2022}} and the 2012 floods in Cameroon\footnote{\url{https://reliefweb.int/disaster/fl-2012-000157-cmr}}) in the real world and 13 referred to past events, often as a brief mention within other topics. The remaining 8 were vague in this regard.
		
		The sample of streams was composed of 19 news events for flood, 7 for fire and 4 for landslide with observations regarding 23 countries. 26 of them were relevant, and the remaining 4 were related, again mostly referring to tsunamis and tidal waves for floods. Only one had an incorrect geolocation with a country hit by a typhoon without a clear reference to floods. 8 of these streams grouped text types discussing different real-world events, or mixed relevant news articles with some that were only related. 20 of them reported on ongoing or very recent news, whereas 13 were (also) about past facts.
		
		For the outliers with long duration, only the news articles at the peak day were inspected, since this verification is time-consuming. We inspected the peak days for 9 outliers about flood, 5 about fire and 1 for landslide. In this sample, all were correctly geolocated and congruent in theme. 12 were relevant to the hazard, 1 was related (a fire in a refugee camp) and 2 mixed relevant and related news articles (e.g. in reporting about a storm event, only some news articles concretely mention floods). All peaks referred to ongoing facts, and one also made a connection to past events. Such outliers attracting considerable media attention were, for example, the 2003 storm Daniel causing floods in Turkey,\footnote{\url{https://en.wikipedia.org/wiki/Storm\_Daniel}} the 2018 Kerala floods in India,\footnote{\url{https://en.wikipedia.org/wiki/2018\_Kerala\_floods}} the 2016 wildfires in Fort McMurray in Canada,\footnote{\url{https://en.wikipedia.org/wiki/2016\_Fort\_McMurray\_wildfire}} or the 2022 Ischia landslides in Italy.\footnote{\url{https://en.wikipedia.org/wiki/2022_Ischia_landslide}}
		
		This is evidence that, in general, the news articles used in \textsc{AttEv-DE} are relevant, or at least related, to the hazard type and properly geolocated. Some cases of theme incongruence within a news event occur when different text types referring to hazards in a country are published on nearby dates, causing them to be merged into the same attention stream. A custom $\theta$ parameter would be needed to split such cases; still, what counts in \textsc{AttEv-DE} is the fact that there was sustained attention to a hazard in a country remains true, even if coverage of different issues overlap. Although many of the spikes are just brief mentions of events in the past, some of them also represent ongoing real-world events receiving only modest media coverage. It is also common for a period of wildfires or floods to be discussed in aggregation, without zooming in on specific occurrences. Finally, some borderline cases on what constitutes a natural hazard also occur, e.g.~fires that are not wildfires or natural phenomena like regularly flooded areas near rivers.

	\subsection{Recall of real-world events}
	
		It is reasonable to expect that not every disaster attracted detectable media attention in Germany, given the implicit newsworthiness factors. For assessing the recall of real-world events in the dataset, we randomly sampled 10 disasters for each of the three hazard types from the ReliefWeb Disaster List\footnote{\url{https://reliefweb.int/disasters}, downloaded from \url{https://data.humdata.org/dataset/reliefweb-disasters-list}} (considering both primary and related hazards and countries) and manually searched for a news event with matching period, country and content. This step is hard to automate because the time it takes for a real-world event to attract media attention may vary, news articles do not always refer to specific locations within a country, and the ReliefWeb database sometimes merges multiple or cascading events over several months into a single entry.
		
		Among these 30 selected disasters, 17 had a clear alignment with a news event in \textsc{AttEv-DE} (for at least some of the events ReliefWeb grouped into a single entry), and another 2 had underspecified but probable candidates for alignment. The remaining 11 real-world events had presumably no or little timely coverage in the \texttt{wiso-net} news database, for instance, the 2013 wildfires in Benin,\footnote{\url{https://reliefweb.int/disaster/fr-2013-000007-ben}} the 2022 floods in Panama\footnote{\url{https://reliefweb.int/disaster/fl-2022-000365-pan}} and the 2017 mudslides as a consequence of flash floods in Cameroon.\footnote{\url{https://reliefweb.int/disaster/ff-2017-000122-cmr}} In particular for landslides, the media may have covered only e.g.~the floods or storms that co-occurred. Still, the fact that 19 of the selected disasters aligned to a news event is evidence that \textsc{AttEv-DE} is anchored in reality, and that it can also expose the lack of coverage of some real-world disasters (once eventual mistakes in classification and geolocation are ruled out).

\section{Limitations}

	Users of \textsc{AttEv-DE} should be aware of the dataset specificities presented so far and its limitations. We reiterate its core nuance: it is a dataset of \textit{attention} dynamics, not to be regarded as a typical disaster database in which news events timely align with real-world events. \textsc{AttEv-DE} aims to capture waves of attention to occurrences of climate events, not only \textit{during} real-world events but also when journalists \textit{recall} them later on, which is equally important in media studies. As fully error-free text processing pipelines are unachievable, in practice the dataset also contains some news articles that talk about the general \textit{topic} of a hazard, without mentioning a concrete event, and other unrelated false positives. Despite our focus on climate-related events, other types of disasters (such as urban fires or landslide accidents in mines) cannot always be easily distinguished.
	
	The limitations in the processing pipeline discussed in previous work \citep{madureira-etal-2026-retrieving,madureira-etal-2026-loud} apply here. In summary, some relevant news articles were inevitably excluded during pre-processing, with an impact on recall. Still, this step was necessary to reduce the the vast number of unrelated entries retrieved by the generous keyword matching procedure. The human annotation of relevance and geolocation involves subjectivity and eventual errors, which influences the LLM evaluation. Besides, the steps of relevance classification and country extraction are impacted by biases and errors by the LLM, resulting both in false negatives (missing news events) and positives (yielding spurious news events); such errors are particularly critical for the less covered countries whose samples of observations are already small. The minimum number of inactive days between different news events is a hyperparameter; we release the raw observations so that the effect of other values can also be investigated and compared. Finally, geolocation at country level should be further controlled for country area or refined for lower administrative levels, depending on the use case. 
	
\begin{figure*}[h]
		\includegraphics[width=16cm]{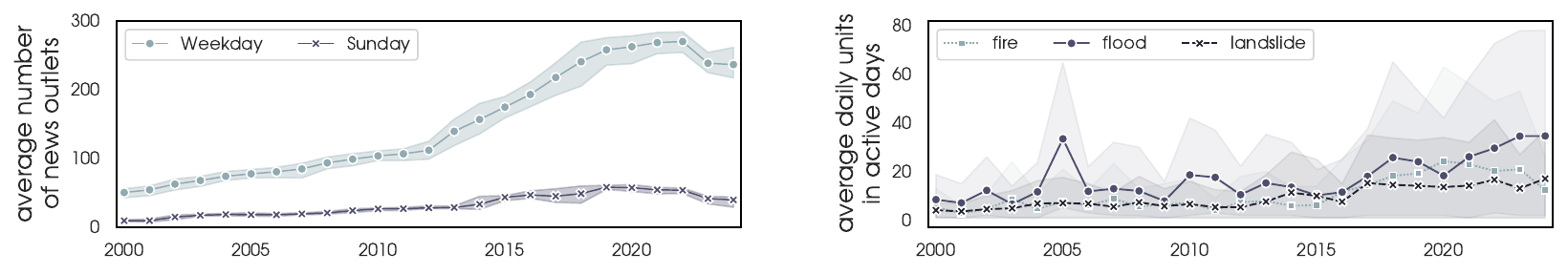}
		\caption{Temporal bias in the observations. Right: the average daily counts of news outlets in the news database increased in recent years. The shaded bands represent the interval containing 90\% of the distribution. Left: the average daily counts of news articles (excluding inactive days) in the final sample also increased in recent years. The shaded bands represent the interval containing 75\% of the distribution.}
		\label{fig:temporal-bias}
	\end{figure*}

	Future analyses using \textsc{AttEv-DE} should consider the temporal biases in the daily attention units. The daily upper bound of attention is not constant: first, because not all news outlets publish content on a daily basis; second, because their inclusion in \texttt{wiso-net} varies throughout the years (as documented in their official page: \url{https://www.wiso-net.de/browse/Alle%20Quellen/Presse}). As shown in Fig.~\ref{fig:temporal-bias} (left), there was a considerable increase in the total number of news outlets included in the database in recent years. Consequently, the average daily number of attention units (considering only the active days) also increased, as illustrated in Fig.~\ref{fig:temporal-bias} (left), directly influencing the volume and peak height measurements. Although the higher number in attention units may still partially reflect an increase in extreme climate events and in \textit{attention} to this topic, it is also due to the larger number of news outlets in \texttt{wiso-net}. Such temporal bias is less discernible in the number of \textit{news events} in Fig.~\ref{fig:peaks-overview}; still, future works should consider using the normalised counts to control for this bias, especially for analyses relying on volume and peak height. For that, we also release a file containing the daily total number of news outlets for the whole period.
	
	\textsc{AttEv-DE} also inherits other known and unknown biases from the \texttt{wiso-net} database. First, it is unclear to what extent \texttt{wiso-net} faithfully represents German news as a whole. It may contain distortions embedded in its inclusion criteria. Besides, several of its entries actually concatenate various different pieces of news, making it particularly difficult to identify and handle all duplicates. We estimated text similarity using MinHash with a Jaccard threshold of 0.8. This was conservative, but the subsequent removal of country duplicates for the same news outlet in the date date helped further reduce this problem. Duplicated texts by the same news outlet across different days that fall below the 0.8 threshold may still occur, but based on our posthoc analysis, reducing the threshold further would not have substantial impact or, at some lower value, would result in different texts discussing the same topic being considered duplicates.

\conclusions  %% \conclusions[modified heading if necessary]

	This paper introduced \textsc{AttEv-DE}, a dataset of 25 years of observations of news about three types of climate hazards around the world in German news outlets. By releasing this resource, we envision a myriad of global, longitudinal studies on how attention patterns vary or evolve by hazard, period, region and groups of news outlets, as well as on the interaction between countries' features (e.g.~susceptibility to a hazard and socio-economic indicators) and coverage. We also hope that \textsc{AttEv-DE} will support studies on the relationship between media attention and international aid, political decision making and public discourse in Germany.
	
	The fact that there were news articles almost every day throughout the period indicates that climate-related hazards received continued media coverage, but the analysis also showed that attention to each hazard type in each country most often came about as one-day peaks. Nevertheless, more than 35\% of the news events lasted longer and had greater volume in diverse shapes, calling for further investigation into the external factors that explain these variations. 
	
	Future work can extend the dataset in several directions. The news can be further classified as referring to past or ongoing real-world facts and aligned with seasonal trends in each region. Besides, it can be mapped to external observations to enrich the dataset with extrinsic measures such as the number of victims, estimated damage, affected infrastructure, etc. Such properties may work as explanatory variables for the different media attention shapes. The pipeline can also be adapted to news databases in other languages. Finally, the classified and geolocated news articles in the \texttt{wiso-net} database can also serve to derive documentation of climate impact to be extracted via text-mining methods.

%% The following commands are for the statements about the availability of data sets and/or software code corresponding to the manuscript.
%% It is strongly recommended to make use of these sections in case data sets and/or software code have been part of your research the article is based on.

%\codeavailability{TEXT} %% use this section when having only software code available

%\dataavailability{TEXT} %% use this section when having only data sets available

\codedataavailability{The code and data will be released upon publication.} %% use this section when having data sets and software code available

%\sampleavailability{TEXT} %% use this section when having geoscientific samples available

%\videosupplement{TEXT} %% use this section when having video supplements available

\appendix

\section{Additional data processing details}    %% Appendix A
\label{app:details}

	The hazard-related keywords used to retrieve the initial sample of texts were the same as in \citep{madureira-etal-2026-retrieving}:
	
	\begin{itemize}
		\item \textbf{fire}: \textit{Flächenbrand, Flächenbränd, Waldbrand, Waldbränd, Wildfeuer, Landschaftsbrand, Landschaftsbränd, Buschfeuer, Vegetationsbrand, Vegetationsbränd, Naturbrand, Naturbränd, Großbrand, Großbränd, Forstbrand, Forstbränd, Heidebrand, Heidebränd}
		
		\item \textbf{flood}: \textit{Überschwemmung, Flut, Hochwasser, Überflutung, Flusshochwasser, Regenfälle, Sturzflut, Gletscherseeausbruch, Gletscherseeausbrüch, Gletschersee-Ausbruchsflut, Jahrhunderthochwasser} 
		
		\item \textbf{landslide}: \textit{Erdrutsch, Felssturz, Felsstürz, Schlammlawine, Massenbewegung, Hangrutsch, Hangbewegung, Rutschung, Bodenrutsch, Hangabrutschung, Murgang, Gerölllawine, Rutschhang, Rutschhäng, Rutschgefahr, Felslawine, Mure}
	\end{itemize}
	
	The inclusion criteria for the rule-based filters also followed the exploratory approach in \citep{madureira-etal-2026-retrieving}. Several texts in \texttt{wiso-net} consist of multiple separate pieces of news concatenated into a single document. In an attempt to split them, we used the abbreviations of typical press agencies names. Eventual duplicates produced by wrongly splitting the same piece of news were later caught by the de-duplication of country observations in the same day. \texttt{html} reminiscent was partially removed using regular expressions. Then, the following filters were applied:
	
	\begin{itemize}
		
		\item Documents must contain at least one keyword related to its assigned hazard. Although this was an imposed criterion for the database query, after splitting concatenated documents, there were a few cases of texts that no longer contained keywords.
		
		\item Documents must contain at least one keyword of its assigned hazard which is \textit{not} an intruder. Intruder keywords are those that contain a sub-string that matches a valid keyword, such as floodlight for flood.
		
		\item The news outlet belongs to the German press according to \texttt{wiso-net}.
		
		\item In case of exact duplicates (regarding all fields), only one instance was kept.
		
		\item The document's ressort does not contain the word \texttt{lokal}, considered to be an indicator of local news in Germany.
		
		\item The number of tokens is at least 30 and no more than 1,700. The thresholds were selected based on empirical observations of the distribution's histogram and by taking into account an initial batch of annotated documents.
		
		\item Documents must contain at least one string matching one of the following: a country name, a nationality (as an adjective or a noun) or a city name.
		
		\item The first token of the document is not the name of a German city followed by a full stop, a usual indicator of local news.
		
		\item The proportion of non-alphabetical characters must be less than 0.11. The threshold was selected based on empirical observations of the distributions, also considering an initial batch of annotated documents.
	\end{itemize}

	The original list of keywords for flood contained the term \textit{Regenfälle} (rainfalls), which may appear in news about floods but refers more directly to storms. An additional post-processing step was added to exclude texts that contained \textit{only} this keyword and no other about floods. These cases were still kept in the gold standard, to enable evaluating the decision of the model against the human in these cases. Because this term was included in the list of keywords in the prompt, some false positives can occur.
	
	The prompts for the relevance classification and geolocation extraction were the same as in \citep{madureira-etal-2026-loud}.
	
	~
	
	The system prompt for relevance classification was:
\begin{lstlisting}[breaklines,basicstyle=\small]
You are an expert in reading news articles carefully and classifying them very precisely based on their references to $hazard events.
\end{lstlisting}
	
	~
		
	The main prompt for relevance classification was:
\begin{lstlisting}[breaklines,basicstyle=\small]
The German news article below must be classified with one of these labels:

- Label 1: At least one sentence in the text refers to a $hazard event.
- Label 0: The text does not refer to any $hazard event.

Some keywords for $hazard in German are: $keywords.

Only concrete, specific and natural $hazard events that happenned or are happenning in the real world are relevant. Articles that mention only the possibility or risk of such an event and general discussions about $hazardplural with no reference to an specific event must be ignored.

Decide which the correct label is and begin your answer with 0 or 1 accordingly. Do not begin your answer with any other word or symbol.

Here is the news article:

$text
\end{lstlisting}
		
	~
	
	The system prompt for geolocation was:
\begin{lstlisting}[breaklines,basicstyle=\small]
You are a very precise information extractor that identifies the country where $hazard occurred as reported in news articles.
You always output the results in JSON format and identify affected countries as ISO 3166-1 alpha-3 codes.
Example: {"country_codes": "DEU;BRA"}
\end{lstlisting}
	
	~
	
	The main prompt for geolocation was:
\begin{lstlisting}[breaklines,basicstyle=\small]
Analyze the news article below and identify the mentioned country or countries where $hazard occurred.
Follow these constraints:
1. Only past or ongoing $hazard are relevant. Ignore possible, future, hypothetical or fictional $hazard and all other types of events.
2. Only include countries that are stated in this news article. Do not use outside knowledge.
3. Return the result strictly in JSON format and convert country names to ISO 3166-1 alpha-3 codes.
4. If no countries are mentioned as being affected by $hazard, return N/A for the country_codes value.
5. If no past or ongoing $hazard are described, return N/A for the country_codes value.
6. Do not include any country for which only other events apart from $hazard are discussed in the text.

Here is the news article:
$text
\end{lstlisting}

	In geolocation, the LLM output a few spurious ISO codes (24 types for landslide, 23 for fire and 105 for flood); these observations were excluded. The distribution of the number of countries extracted by the LLM for each text in the gold standard was 552, 46, 15, 2 and 2 for one to five countries, respectively. This is similar to the annotated distribution with 529, 55, 22, 7 and 4. There was thus no evidence that the LLM's matches are due to long lists of wrong predictions, that would increase recall but reduce precision.

	%(timeseries) bash-5.3$ python3 create_time_series.py --hazard flood
	%105 spurious ISO codes will be ignored.
	%(timeseries) bash-5.3$ python3 create_time_series.py %--hazard fire
	%23 spurious ISO codes will be ignored.
	%(timeseries) bash-5.3$ python3 create_time_series.py %--hazard landslide
	%24 spurious ISO codes will be ignored.

\section{Data files}
\label{app:files}

	The file of raw observations (\texttt{observations.parquet}) contains five columns: \texttt{uid} is a unique identifier that maps to specific entries in the news database; \texttt{date} is the day of the news article according to \texttt{wiso-net}, which we take to be the publication date; \texttt{news\_outlet} is the identifier of the news outlet; \texttt{country} contains the ISO-3 country code; and \texttt{hazard} is one of the three hazard types (fire, flood or landslide).
	
	Since the database queries were done separately for each hazard type, we have no information on how entries align across hazards. Each internally created \texttt{uid} value maps to a unique database entry within each hazard. 
	
	The file \texttt{timeseries.parquet} contains three columns indexed by the daily dates from Jan 1, 2000 to Dec 31, 2024: \texttt{country} is the ISO-3 country code; \texttt{hazard} is the hazard type; and \texttt{count} is the number of attention units observed in the for the corresponding hazard type, country and date.
	
	These two files are released so as to allow observations to be grouped in other ways according to the needs of each user.
	
	The file \texttt{news\_events.parquet} contains all identified news events using $\theta=5$, which yielded the analysis presented in this paper, with the following measures:
	
	\begin{itemize}
		\item \texttt{event\_id}: a unique identifier for each news event
		
		\item \texttt{first\_day}: the date when the news event starts (i.e.~the first active day)
		
		\item \texttt{peak\_day}: the date when the news event reaches the maximum daily count
		
		\item \texttt{last\_day}: the date when the news event end (i.e.~the last active day)
		
		\item \texttt{count\_at\_peak}: the count of attention units at the peak day
		
		\item \texttt{total\_volume}: the sum of all attention units (all daily counts) in the news event
		
		\item \texttt{volume\_left}: the sum of attention units (all daily counts) on days before the peak
		
		\item \texttt{volume\_right}: the sum of attention units (all daily counts) on days after the peak
		
		\item \texttt{duration}: the total number of days of the news event, from the first active day to the last active day, including inactive days in between
		
		\item \texttt{days\_since\_last}: the number of days since the last news event ended for the same hazard and country
		
		\item \texttt{count\_sequence\_in\_event}: the sequence of daily counts during the news event
		
		\item \texttt{peak\_t}: the relative day of the peak, in relation to the first day which is 0
		
		\item \texttt{country}: the ISO-3 code of the country
		
		\item \texttt{n\_outlets}: the number of news outlets that reported during the news event
		
		\item \texttt{news\_uids}: the unique identifiers of the news articles assigned to the news event
		
		\item \texttt{outlets}: the list of identifiers of news outlets that reported during the news event
		
		\item \texttt{n\_active\_days}: the number of active days during the news event
		
		\item \texttt{n\_inactive\_days}: the number of inactive days during the news event
		
		\item \texttt{is\_spike}: \texttt{True} if \texttt{duration} is 1, else \texttt{False}
		
		\item \texttt{is\_blip}: \texttt{True} if the \texttt{duration} is 1 and the \texttt{total\_volume} is 1, else \texttt{False}
		
		\item \texttt{days\_to\_peak}: number of days before the peak day
		
		\item \texttt{days\_to\_fade}: number of days after the peak day
		
		\item \texttt{daily\_total\_outlets}: total number of news outlets included in \texttt{wiso-net} in each day, which can be used for normalisation
		
		\item \texttt{diffs}: a sequence representing whether the daily counts go up (1), stay constant (0) or go down (-1) from one day to another during the news event
		
		\item \texttt{movements}: a sequence representing whether the daily counts go up, stay constant or go down from one day to another during the news event, collapsing contiguous repeated movements into one
		
		\item \texttt{volume\_left\_weight}: the value of \texttt{volume\_left} divided by \texttt{total\_volume}
		
		\item \texttt{volume\_peak\_weight}: the value of \texttt{count\_at\_peak} divided by \texttt{total\_volume}
		
		\item \texttt{volume\_right\_weight}: the value of \texttt{volume\_right} divided by \texttt{total\_volume}
		
		\item \texttt{hazard}: hazard type (fire, flood or landslide)
		
		\item \texttt{year}: the year of the news event's first day
		
		\item \texttt{region}: the region of the country, as defined by the United Nations Statistics Division.
		
		\item \texttt{subregion}: the subregion of the country, as defined by the United Nations Statistics Division.\footnote{Source: \url[]{https://unstats.un.org/unsd/methodology/m49/overview/}} 
		
	\end{itemize}

%\section{Additional Results}   
%\label{app:results}

\noappendix       %% use this to mark the end of the appendix section. Otherwise the figures might be numbered incorrectly (e.g. 10 instead of 1).

%% Regarding figures and tables in appendices, the following two options are possible depending on your general handling of figures and tables in the manuscript environment:

%% Option 1: If you sorted all figures and tables into the sections of the text, please also sort the appendix figures and appendix tables into the respective appendix sections.
%% They will be correctly named automatically.

%% Option 2: If you put all figures after the reference list, please insert appendix tables and figures after the normal tables and figures.
%% To rename them correctly to A1, A2, etc., please add the following commands in front of them:

\appendixfigures  %% needs to be added in front of appendix figures

\clearpage
\appendixtables   %% needs to be added in front of appendix tables

	\begin{table*}[h]
		\caption{Counts of news events, active days and observations for all countries in \textsc{AttEv-DE} (part 1/3).}
			
		\footnotesize
		\renewcommand{\arraystretch}{0.5}
		\begin{tabular}{l|rrr|rrr|rrr}
			\tophline
			& \multicolumn{3}{c}{\textbf{Fire}} & \multicolumn{3}{c}{\textbf{Flood}} & \multicolumn{3}{c}{\textbf{Landslide}} \\
			& Events & Days & Units & Events & Days & Units & Events & Days & Units \\
			\middlehline
				ABW & 0 & 0 & 0 & 0 & 0 & 0 & 1 & 1 & 1 \\
				AFG & 5 & 5 & 17 & 119 & 200 & 1,164 & 38 & 61 & 473 \\
				AGO & 4 & 9 & 18 & 26 & 31 & 64 & 1 & 1 & 1 \\
				ALB & 25 & 36 & 167 & 17 & 30 & 78 & 2 & 2 & 2 \\
				ARE & 1 & 1 & 1 & 20 & 40 & 153 & 0 & 0 & 0 \\
				ARG & 23 & 32 & 93 & 90 & 133 & 338 & 9 & 13 & 49 \\
				ASM & 0 & 0 & 0 & 2 & 3 & 5 & 0 & 0 & 0 \\
				ATA & 1 & 1 & 1 & 0 & 0 & 0 & 0 & 0 & 0 \\
				ATG & 0 & 0 & 0 & 3 & 7 & 50 & 0 & 0 & 0 \\
				AUS & 302 & 1,102 & 7,565 & 275 & 847 & 5,850 & 33 & 48 & 239 \\
				AUT & 53 & 72 & 343 & 396 & 1,149 & 6,258 & 237 & 512 & 3,164 \\
				AZE & 1 & 1 & 1 & 5 & 6 & 26 & 0 & 0 & 0 \\
				BDI & 0 & 0 & 0 & 21 & 30 & 66 & 7 & 9 & 21 \\
				BEL & 31 & 44 & 133 & 127 & 243 & 1,259 & 6 & 9 & 20 \\
				BEN & 0 & 0 & 0 & 18 & 23 & 33 & 0 & 0 & 0 \\
				BFA & 1 & 1 & 1 & 44 & 77 & 157 & 2 & 2 & 7 \\
				BGD & 2 & 2 & 7 & 364 & 836 & 2,734 & 42 & 63 & 350 \\
				BGR & 31 & 74 & 460 & 68 & 154 & 755 & 5 & 6 & 7 \\
				BHR & 0 & 0 & 0 & 1 & 4 & 14 & 0 & 0 & 0 \\
				BHS & 0 & 0 & 0 & 20 & 45 & 312 & 1 & 2 & 2 \\
				BIH & 13 & 16 & 48 & 89 & 189 & 815 & 17 & 39 & 199 \\
				BLM & 0 & 0 & 0 & 1 & 1 & 2 & 0 & 0 & 0 \\
				BLR & 2 & 3 & 9 & 4 & 4 & 4 & 0 & 0 & 0 \\
				BLZ & 0 & 0 & 0 & 4 & 7 & 26 & 0 & 0 & 0 \\
				BMU & 0 & 0 & 0 & 4 & 5 & 9 & 0 & 0 & 0 \\
				BOL & 35 & 75 & 309 & 81 & 117 & 289 & 22 & 35 & 85 \\
				BRA & 132 & 396 & 2,379 & 245 & 541 & 2,650 & 136 & 353 & 2,724 \\
				BRB & 0 & 0 & 0 & 2 & 2 & 2 & 0 & 0 & 0 \\
				BRN & 2 & 2 & 2 & 0 & 0 & 0 & 0 & 0 & 0 \\
				BTN & 0 & 0 & 0 & 17 & 22 & 58 & 5 & 9 & 32 \\
				BWA & 1 & 1 & 1 & 20 & 32 & 67 & 0 & 0 & 0 \\
				CAF & 0 & 0 & 0 & 7 & 7 & 9 & 1 & 2 & 5 \\
				CAN & 187 & 555 & 3,651 & 98 & 163 & 728 & 26 & 41 & 177 \\
				CHE & 48 & 69 & 224 & 420 & 985 & 3,183 & 304 & 617 & 3,167 \\
				CHL & 47 & 113 & 813 & 73 & 126 & 472 & 44 & 65 & 265 \\
				CHN & 34 & 44 & 320 & 388 & 1,140 & 5,443 & 219 & 562 & 3,741 \\
				CIV & 2 & 2 & 2 & 15 & 18 & 84 & 2 & 3 & 13 \\
				CMR & 2 & 2 & 2 & 28 & 39 & 74 & 18 & 26 & 40 \\
				COD & 7 & 13 & 50 & 46 & 64 & 265 & 36 & 51 & 306 \\
				COG & 1 & 1 & 2 & 3 & 3 & 7 & 1 & 1 & 2 \\
				COL & 19 & 31 & 84 & 91 & 119 & 454 & 99 & 149 & 1,012 \\
				COM & 0 & 0 & 0 & 2 & 6 & 38 & 1 & 1 & 1 \\
				CRI & 0 & 0 & 0 & 16 & 19 & 37 & 16 & 22 & 76 \\
				CUB & 0 & 0 & 0 & 59 & 130 & 793 & 6 & 11 & 24 \\
				CYM & 0 & 0 & 0 & 4 & 5 & 7 & 2 & 2 & 2 \\
				CYP & 30 & 53 & 354 & 6 & 8 & 20 & 0 & 0 & 0 \\
				CZE & 84 & 206 & 850 & 394 & 1,255 & 5,019 & 74 & 95 & 132 \\
				DJI & 0 & 0 & 0 & 3 & 5 & 10 & 0 & 0 & 0 \\
				DMA & 0 & 0 & 0 & 7 & 12 & 83 & 6 & 10 & 51 \\
				DNK & 11 & 11 & 93 & 131 & 186 & 568 & 11 & 22 & 211 \\
				DOM & 0 & 0 & 0 & 49 & 131 & 624 & 17 & 28 & 136 \\
				DZA & 12 & 33 & 548 & 35 & 61 & 151 & 4 & 8 & 38 \\
				ECU & 9 & 12 & 22 & 46 & 66 & 176 & 44 & 65 & 249 \\
				EGY & 1 & 1 & 1 & 147 & 195 & 392 & 9 & 17 & 100 \\
				ERI & 0 & 0 & 0 & 5 & 5 & 9 & 1 & 1 & 1 \\
				ESH & 0 & 0 & 0 & 2 & 2 & 2 & 0 & 0 & 0 \\
				ESP & 259 & 856 & 7,716 & 273 & 642 & 5,362 & 116 & 165 & 863 \\
				EST & 2 & 2 & 3 & 9 & 9 & 15 & 0 & 0 & 0 \\
				ETH & 4 & 9 & 25 & 93 & 149 & 484 & 13 & 21 & 168 \\
				FIN & 8 & 13 & 32 & 13 & 21 & 69 & 0 & 0 & 0 \\
				FJI & 0 & 0 & 0 & 29 & 50 & 259 & 4 & 4 & 22 \\
				FRA & 175 & 484 & 3,865 & 426 & 1,131 & 5,728 & 120 & 174 & 884 \\
				FRO & 0 & 0 & 0 & 1 & 1 & 1 & 0 & 0 & 0 \\
				FSM & 0 & 0 & 0 & 2 & 2 & 3 & 1 & 2 & 2 \\
				GAB & 0 & 0 & 0 & 1 & 1 & 1 & 0 & 0 & 0 \\
				GBR & 29 & 46 & 191 & 288 & 771 & 4,028 & 64 & 97 & 400 \\
				GEO & 0 & 0 & 0 & 18 & 31 & 232 & 10 & 14 & 112 \\
				GHA & 1 & 1 & 1 & 59 & 90 & 311 & 4 & 6 & 6 \\
				GIN & 1 & 1 & 1 & 8 & 11 & 13 & 1 & 1 & 11 \\
			\bottomhline
		\end{tabular}
	
		\label{tab:all-countries}
		\belowtable{Continues...} 
	\end{table*}

	\clearpage

	\begin{table*}[h]
		\caption{Counts of news events, active days and observations for all countries in \textsc{AttEv-DE} (part 2/3).}
		
		\footnotesize
		\renewcommand{\arraystretch}{0.5}
		\begin{tabular}{l|rrr|rrr|rrr}
			\tophline
			& \multicolumn{3}{c}{\textbf{Fire}} & \multicolumn{3}{c}{\textbf{Flood}} & \multicolumn{3}{c}{\textbf{Landslide}} \\
			& Events & Days & Units & Events & Days & Units & Events & Days & Units \\
			\middlehline
				GLP & 0 & 0 & 0 & 2 & 2 & 3 & 0 & 0 & 0 \\
				GMB & 3 & 3 & 4 & 19 & 23 & 24 & 1 & 1 & 1 \\
				GNB & 0 & 0 & 0 & 2 & 2 & 2 & 0 & 0 & 0 \\
				GRC & 268 & 1,119 & 10,731 & 173 & 348 & 2,617 & 61 & 87 & 524 \\
				GRL & 9 & 12 & 21 & 11 & 23 & 52 & 8 & 13 & 27 \\
				GTM & 3 & 6 & 32 & 55 & 99 & 533 & 55 & 122 & 875 \\
				GUY & 1 & 1 & 1 & 6 & 6 & 6 & 0 & 0 & 0 \\
				HKG & 1 & 2 & 2 & 10 & 12 & 56 & 3 & 3 & 39 \\
				HND & 5 & 10 & 43 & 69 & 120 & 590 & 26 & 53 & 400 \\
				HRV & 56 & 146 & 862 & 64 & 131 & 747 & 9 & 14 & 23 \\
				HTI & 1 & 1 & 1 & 134 & 336 & 1,650 & 48 & 91 & 410 \\
				HUN & 5 & 5 & 5 & 159 & 300 & 1,066 & 9 & 18 & 49 \\
				IDN & 143 & 253 & 620 & 306 & 1,028 & 6,396 & 136 & 290 & 2,662 \\
				IND & 19 & 22 & 55 & 390 & 1,688 & 9,334 & 173 & 378 & 2,630 \\
				IRL & 4 & 4 & 8 & 39 & 64 & 251 & 2 & 3 & 11 \\
				IRN & 2 & 2 & 3 & 36 & 80 & 319 & 10 & 15 & 37 \\
				IRQ & 10 & 11 & 12 & 38 & 50 & 190 & 2 & 2 & 2 \\
				ISL & 0 & 0 & 0 & 39 & 58 & 192 & 4 & 5 & 7 \\
				ISR & 76 & 131 & 502 & 43 & 56 & 230 & 6 & 6 & 10 \\
				ITA & 135 & 444 & 4,785 & 458 & 1,426 & 9,403 & 308 & 618 & 4,544 \\
				JAM & 0 & 0 & 0 & 25 & 44 & 134 & 10 & 11 & 37 \\
				JOR & 1 & 1 & 1 & 16 & 32 & 201 & 1 & 1 & 1 \\
				JPN & 6 & 6 & 7 & 307 & 923 & 5,821 & 114 & 274 & 2,783 \\
				KAZ & 4 & 5 & 7 & 11 & 27 & 260 & 3 & 4 & 15 \\
				KEN & 3 & 5 & 18 & 148 & 262 & 932 & 18 & 31 & 71 \\
				KGZ & 0 & 0 & 0 & 6 & 6 & 6 & 8 & 8 & 27 \\
				KHM & 2 & 2 & 30 & 62 & 139 & 463 & 4 & 4 & 7 \\
				KIR & 0 & 0 & 0 & 23 & 28 & 45 & 1 & 1 & 1 \\
				KOR & 7 & 9 & 88 & 48 & 87 & 448 & 16 & 33 & 175 \\
				KWT & 2 & 3 & 3 & 1 & 1 & 1 & 0 & 0 & 0 \\
				LAO & 6 & 6 & 35 & 25 & 66 & 294 & 4 & 4 & 23 \\
				LBN & 13 & 20 & 63 & 11 & 17 & 22 & 1 & 1 & 3 \\
				LBR & 0 & 0 & 0 & 9 & 10 & 22 & 1 & 1 & 5 \\
				LBY & 4 & 8 & 33 & 17 & 78 & 1,450 & 1 & 2 & 15 \\
				LCA & 0 & 0 & 0 & 2 & 2 & 3 & 0 & 0 & 0 \\
				LIE & 3 & 3 & 3 & 13 & 14 & 15 & 2 & 2 & 2 \\
				LKA & 1 & 1 & 1 & 203 & 916 & 5,029 & 33 & 66 & 539 \\
				LSO & 1 & 1 & 1 & 9 & 15 & 47 & 2 & 2 & 2 \\
				LTU & 2 & 3 & 4 & 10 & 11 & 11 & 0 & 0 & 0 \\
				LUX & 1 & 1 & 1 & 114 & 174 & 403 & 14 & 15 & 22 \\
				LVA & 4 & 8 & 67 & 10 & 10 & 10 & 1 & 1 & 1 \\
				MAC & 0 & 0 & 0 & 1 & 1 & 23 & 0 & 0 & 0 \\
				MAF & 0 & 0 & 0 & 2 & 7 & 27 & 0 & 0 & 0 \\
				MAR & 6 & 7 & 22 & 46 & 60 & 167 & 9 & 14 & 69 \\
				MCO & 0 & 0 & 0 & 2 & 2 & 2 & 0 & 0 & 0 \\
				MDA & 0 & 0 & 0 & 23 & 28 & 37 & 2 & 2 & 2 \\
				MDG & 5 & 5 & 6 & 54 & 102 & 325 & 16 & 27 & 117 \\
				MDV & 0 & 0 & 0 & 61 & 164 & 773 & 0 & 0 & 0 \\
				MEX & 39 & 62 & 227 & 139 & 310 & 1,917 & 61 & 138 & 984 \\
				MHL & 0 & 0 & 0 & 11 & 12 & 92 & 0 & 0 & 0 \\
				MKD & 13 & 31 & 146 & 12 & 15 & 87 & 1 & 1 & 22 \\
				MLI & 0 & 0 & 0 & 36 & 56 & 136 & 0 & 0 & 0 \\
				MLT & 0 & 0 & 0 & 1 & 1 & 1 & 1 & 1 & 1 \\
				MMR & 6 & 6 & 34 & 120 & 264 & 1,051 & 28 & 51 & 613 \\
				MNE & 14 & 33 & 271 & 8 & 15 & 31 & 4 & 5 & 33 \\
				MNG & 9 & 11 & 21 & 8 & 8 & 16 & 1 & 1 & 1 \\
				MOZ & 6 & 6 & 11 & 202 & 609 & 2,722 & 6 & 7 & 34 \\
				MRT & 0 & 0 & 0 & 16 & 28 & 37 & 1 & 1 & 1 \\
				MTQ & 0 & 0 & 0 & 0 & 0 & 0 & 1 & 1 & 1 \\
				MUS & 0 & 0 & 0 & 5 & 8 & 15 & 1 & 1 & 1 \\
				MWI & 2 & 3 & 4 & 100 & 197 & 779 & 5 & 14 & 87 \\
				MYS & 35 & 42 & 62 & 72 & 168 & 809 & 17 & 23 & 58 \\
				NAM & 5 & 6 & 6 & 31 & 35 & 53 & 0 & 0 & 0 \\
				NCL & 0 & 0 & 0 & 2 & 2 & 3 & 0 & 0 & 0 \\
				NER & 0 & 0 & 0 & 46 & 80 & 203 & 0 & 0 & 0 \\
				NGA & 5 & 7 & 16 & 74 & 130 & 569 & 2 & 2 & 2 \\
				NIC & 9 & 13 & 35 & 83 & 140 & 530 & 38 & 64 & 302 \\
				NLD & 34 & 54 & 260 & 336 & 646 & 1,810 & 6 & 6 & 10 \\
				NOR & 5 & 10 & 80 & 47 & 81 & 352 & 79 & 114 & 910 \\
				NPL & 6 & 6 & 23 & 148 & 329 & 1,564 & 143 & 310 & 1,529 \\
				NRU & 0 & 0 & 0 & 2 & 2 & 7 & 0 & 0 & 0 \\
				NZL & 12 & 17 & 53 & 94 & 165 & 919 & 45 & 63 & 316 \\
				OMN & 0 & 0 & 0 & 22 & 28 & 94 & 0 & 0 & 0 \\
			\bottomhline
		\end{tabular}
	
	\label{tab:all-countries2}
	\belowtable{Continues...} 
\end{table*}
\clearpage

	\begin{table*}[h]
	\caption{Counts of news events, active days and observations for all countries in \textsc{AttEv-DE} (part 3/3).}
	
	\footnotesize
	\renewcommand{\arraystretch}{0.5}
	\begin{tabular}{l|rrr|rrr|rrr}
		\tophline
		& \multicolumn{3}{c}{\textbf{Fire}} & \multicolumn{3}{c}{\textbf{Flood}} & \multicolumn{3}{c}{\textbf{Landslide}} \\
		& Events & Days & Units & Events & Days & Units & Events & Days & Units \\
		\middlehline	
			PAK & 7 & 10 & 32 & 266 & 1,026 & 6,634 & 89 & 170 & 813 \\
			PAN & 1 & 4 & 26 & 22 & 35 & 128 & 15 & 21 & 80 \\
			PER & 13 & 23 & 78 & 128 & 235 & 933 & 103 & 165 & 635 \\
			PHL & 9 & 9 & 9 & 249 & 741 & 4,791 & 152 & 407 & 3,563 \\
			PLW & 0 & 0 & 0 & 3 & 4 & 4 & 0 & 0 & 0 \\
			PNG & 3 & 4 & 4 & 44 & 61 & 116 & 19 & 36 & 603 \\
			POL & 56 & 75 & 140 & 379 & 1,277 & 4,941 & 23 & 34 & 94 \\
			PRI & 0 & 0 & 0 & 11 & 19 & 67 & 2 & 2 & 2 \\
			PRK & 3 & 5 & 22 & 128 & 260 & 903 & 13 & 18 & 32 \\
			PRT & 230 & 684 & 5,186 & 109 & 177 & 557 & 30 & 39 & 208 \\
			PRY & 7 & 15 & 51 & 15 & 22 & 71 & 2 & 2 & 4 \\
			PSE & 2 & 4 & 20 & 12 & 19 & 87 & 0 & 0 & 0 \\
			PYF & 0 & 0 & 0 & 2 & 3 & 6 & 0 & 0 & 0 \\
			QAT & 0 & 0 & 0 & 6 & 10 & 40 & 0 & 0 & 0 \\
			REU & 0 & 0 & 0 & 1 & 2 & 2 & 0 & 0 & 0 \\
			ROU & 13 & 20 & 49 & 188 & 567 & 2,011 & 18 & 22 & 45 \\
			RUS & 237 & 712 & 3,621 & 170 & 350 & 1,691 & 53 & 66 & 132 \\
			RWA & 2 & 2 & 2 & 28 & 39 & 82 & 11 & 14 & 35 \\
			SAU & 3 & 3 & 3 & 28 & 44 & 198 & 2 & 2 & 2 \\
			SDN & 0 & 0 & 0 & 87 & 144 & 494 & 0 & 0 & 0 \\
			SEN & 4 & 6 & 23 & 37 & 63 & 160 & 0 & 0 & 0 \\
			SGP & 6 & 8 & 12 & 4 & 8 & 34 & 0 & 0 & 0 \\
			SLB & 0 & 0 & 0 & 14 & 25 & 87 & 3 & 3 & 11 \\
			SLE & 2 & 2 & 2 & 23 & 35 & 239 & 18 & 33 & 350 \\
			SLV & 0 & 0 & 0 & 47 & 78 & 480 & 32 & 75 & 463 \\
			SMR & 0 & 0 & 0 & 1 & 1 & 1 & 0 & 0 & 0 \\
			SOM & 1 & 1 & 1 & 112 & 224 & 707 & 3 & 4 & 13 \\
			SRB & 5 & 12 & 29 & 80 & 190 & 989 & 11 & 19 & 102 \\
			SSD & 0 & 0 & 0 & 72 & 121 & 489 & 0 & 0 & 0 \\
			SUR & 1 & 1 & 1 & 5 & 5 & 7 & 1 & 1 & 3 \\
			SVK & 8 & 11 & 24 & 65 & 153 & 684 & 4 & 7 & 52 \\
			SVN & 10 & 24 & 139 & 59 & 164 & 1,246 & 13 & 31 & 369 \\
			SWE & 60 & 129 & 1,106 & 39 & 61 & 221 & 8 & 12 & 144 \\
			SWZ & 3 & 4 & 16 & 10 & 13 & 22 & 0 & 0 & 0 \\
			SXM & 0 & 0 & 0 & 2 & 5 & 20 & 0 & 0 & 0 \\
			SYC & 0 & 0 & 0 & 11 & 29 & 101 & 2 & 6 & 12 \\
			SYR & 14 & 18 & 30 & 29 & 37 & 95 & 2 & 3 & 6 \\
			TCA & 0 & 0 & 0 & 3 & 4 & 22 & 0 & 0 & 0 \\
			TCD & 0 & 0 & 0 & 24 & 43 & 146 & 0 & 0 & 0 \\
			TGO & 0 & 0 & 0 & 8 & 16 & 48 & 0 & 0 & 0 \\
			THA & 13 & 17 & 64 & 276 & 1,150 & 7,404 & 18 & 31 & 135 \\
			TJK & 0 & 0 & 0 & 6 & 7 & 9 & 6 & 6 & 11 \\
			TLS & 0 & 0 & 0 & 4 & 9 & 124 & 1 & 5 & 61 \\
			TON & 0 & 0 & 0 & 12 & 24 & 416 & 1 & 4 & 4 \\
			TTO & 0 & 0 & 0 & 7 & 8 & 12 & 1 & 1 & 1 \\
			TUN & 7 & 14 & 159 & 25 & 29 & 85 & 4 & 4 & 4 \\
			TUR & 94 & 221 & 2,650 & 158 & 275 & 1,677 & 43 & 63 & 254 \\
			TUV & 0 & 0 & 0 & 46 & 56 & 92 & 0 & 0 & 0 \\
			TWN & 0 & 0 & 0 & 56 & 103 & 437 & 47 & 84 & 464 \\
			TZA & 13 & 25 & 321 & 58 & 91 & 277 & 16 & 23 & 65 \\
			UGA & 2 & 2 & 2 & 72 & 122 & 404 & 36 & 47 & 172 \\
			UKR & 59 & 110 & 535 & 105 & 228 & 1,507 & 4 & 4 & 4 \\
			URY & 1 & 1 & 2 & 8 & 13 & 63 & 2 & 2 & 9 \\
			USA & 402 & 2,158 & 18,077 & 460 & 2,320 & 16,406 & 189 & 342 & 1,977 \\
			UZB & 0 & 0 & 0 & 3 & 3 & 3 & 0 & 0 & 0 \\
			VAT & 0 & 0 & 0 & 0 & 0 & 0 & 1 & 1 & 1 \\
			VCT & 0 & 0 & 0 & 1 & 1 & 12 & 2 & 4 & 6 \\
			VEN & 9 & 12 & 33 & 68 & 128 & 312 & 33 & 51 & 275 \\
			VGB & 0 & 0 & 0 & 3 & 6 & 13 & 0 & 0 & 0 \\
			VIR & 0 & 0 & 0 & 3 & 4 & 7 & 0 & 0 & 0 \\
			VNM & 1 & 1 & 1 & 163 & 381 & 1,866 & 54 & 96 & 622 \\
			VUT & 0 & 0 & 0 & 16 & 26 & 193 & 5 & 8 & 43 \\
			WSM & 0 & 0 & 0 & 14 & 25 & 108 & 3 & 4 & 6 \\
			YEM & 1 & 1 & 4 & 48 & 71 & 230 & 8 & 11 & 50 \\
			ZAF & 58 & 80 & 369 & 104 & 213 & 796 & 28 & 44 & 400 \\
			ZMB & 2 & 2 & 5 & 46 & 75 & 141 & 2 & 2 & 3 \\
			ZWE & 5 & 10 & 53 & 74 & 159 & 703 & 4 & 6 & 32 \\
		\bottomhline
	\end{tabular}
	
	\label{tab:all-countries3}
	\belowtable{End.} 
\end{table*}
\clearpage
%% Please add \clearpage between each table and/or figure. Further guidelines on figures and tables can be found below.

\authorcontribution{BM: data curation, formal analysis, visualisation, software, writing - original draft, review and editing. AN: conceptualisation, funding acquisition, resources, review and editing. MB: conceptualisation, funding acquisition, project administration, review and editing.} %% this section is mandatory

\competinginterests{The authors declare that they have no conflict of interest.} %% this section is mandatory even if you declare that no competing interests are present

%\disclaimer{TEXT} %% optional section

\begin{acknowledgements}
We thank Marc Keuschnigg for his contribution to the project's conceptualisation.
\end{acknowledgements}

%% REFERENCES

%% The reference list is compiled as follows:

%\begin{thebibliography}{}

%\bibitem[AUTHOR(YEAR)]{LABEL1}
%REFERENCE 1

%\bibitem[AUTHOR(YEAR)]{LABEL2}
%REFERENCE 2

%\end{thebibliography}

\bibliographystyle{copernicus}
\bibliography{refs.bib}

\end{document}